\documentclass[10pt]{article}
\usepackage[preprint]{tmlr}

\usepackage[utf8]{inputenc}
\usepackage{amsmath,amssymb,amsthm,bm}
\usepackage{graphicx}
\usepackage{booktabs,tabularx,array,multirow}
\usepackage[table]{xcolor}
\usepackage{enumitem}
\usepackage{microtype}
\usepackage[colorlinks=true,linkcolor=navy,citecolor=navy,urlcolor=navy]{hyperref}
\usepackage[capitalise,noabbrev]{cleveref}
\usepackage{caption}

\definecolor{navy}{HTML}{23405D}
\definecolor{tealc}{HTML}{1F8A96}    
\definecolor{orangec}{HTML}{D9772B}  
\definecolor{humanc}{HTML}{2F6DB5}   
\definecolor{robotc}{HTML}{8A5BA8}   

\theoremstyle{plain}
\theoremstyle{definition}
\newtheorem{definition}{Definition}
\newtheorem{thesis}{Thesis}

\newtheorem{lemma}{Lemma}
\newtheorem{proposition}{Proposition}
\newtheorem{corollary}{Corollary}
\crefname{corollary}{Corollary}{Corollaries}
\theoremstyle{remark}

\newcommand{\ps}{p^\star}
\newcommand{\etab}{\bm{\eta}}
\newcommand{\uvec}{\vec{u}}
\newcommand{\gvec}{\vec{g}}
\definecolor{newgreen}{rgb}{0,0.55,0}
\definecolor{purp}{rgb}{0.55,0.1,0.75}
\allowdisplaybreaks[3]
\newcommand{\steplab}[1]{\makebox[3.95cm][l]{\small\textcolor{navy}{\textbf{#1}}}}
\newcommand{\stepnote}[1]{\makebox[3.95cm][l]{\footnotesize\textcolor{gray}{#1}}}
\usepackage[most]{tcolorbox}
\newtcolorbox{takeaway}{enhanced,breakable,colback=white,colframe=black!55,boxrule=0.6pt,arc=1pt,left=6pt,right=6pt,top=4pt,bottom=4pt,before skip=8pt,after skip=8pt}
\newcommand{\so}[1]{\begin{takeaway}\textbf{Key takeaway.} #1\end{takeaway}}
\newtcolorbox{workedexample}[1]{enhanced,breakable,colback=black!5,colframe=black!5,boxrule=0pt,arc=1pt,left=6pt,right=6pt,top=4pt,bottom=4pt,before skip=8pt,after skip=8pt,title={#1},coltitle=black,fonttitle=\bfseries,colbacktitle=black!5,attach title to upper={\ \ }}

\setlist{itemsep=2pt,topsep=4pt}
\title{Teaming Without Capitulation:\\Measuring How Human--AI Teams Co-Adapt}

\author{\name Matthew Gombolay \email matthew.gombolay@cc.gatech.edu\\
      \addr CORE Robotics Lab, Georgia Institute of Technology}

\def\month{MM}
\def\year{YYYY}
\def\openreview{\url{https://openreview.net/forum?id=XXXX}}

\begin{document}
\maketitle

\begin{abstract}
\noindent
A long-standing goal of human--machine teaming is a team that performs better than its best member. Yet, a meta-analysis of 106 experiments found that human--AI teams, on average, outperform the human alone (Hedges' $g = 0.64$) while underperforming the better of the human and the AI ($g = -0.23$). We propose a novel mathematical framework for human--machine teaming in which co-adaptation itself can make teaming hard. We model a team as two partners who each adapt to the other through a mental model of the other. We build on a decomposition of game dynamics from the study of learning in multi-agent systems. Our key insight is that the team's joint update splits into a pull toward equilibrium and a curl, a rotation that appears when the two mental models disagree, even when both partners share the goal. Misaligned goals also create curl when the partners' models of the task let their actions interact. When the disagreement is large enough, the curl turns the team around its equilibrium on every round, and with large enough steps the team spirals outward. We show that settling, model repair, and continued responsiveness are distinct properties of a team. We derive a correction that the robot alone applies, which lets the team settle at larger step sizes under stated conditions without changing either partner's model. We also construct two teams whose object settles at the same final position, one in which both partners keep adapting and one in which the human holds a fixed push. These results motivate evaluating how a team adapted alongside its task performance. We propose a model-dependent teaming index and call for experiments that test whether the model describes how people and agents adapt. Connections to over-reliance, sycophancy, and algorithm aversion, the tendency to abandon an algorithm after seeing the algorithm err, remain hypotheses rather than explanations of prior findings.
\end{abstract}


\section{Introduction}
\label{sec:intro}

Is a human--AI team better than its best member? \citet{vaccaro2024} pooled 106 experiments and found that, on average, the team is not. Teams beat the human working alone, by a standardized mean difference of $g = 0.64$ [0.53, 0.74], but fell short of the better of the human and the AI working alone, by $g = -0.23$ [$-0.39$, $-0.07$]. Most studies report the first comparison, which \citeauthor{vaccaro2024} call \emph{human augmentation}. The second comparison, which \citeauthor{vaccaro2024} call \emph{human--AI synergy}, decides whether forming the team adds value beyond its best member. We note that this criterion matches what \citet{bansal2021} call complementary performance. In this work, we develop a model of one way in which co-adapting teams can fall short of their best member, and a proposed way to measure how such teams adapt.

The human factors literature defines a team as ``a distinguishable set of two or more people who interact dynamically, interdependently, and adaptively toward a common and valued goal/\allowbreak objective/\allowbreak mission'' \citep[p.~4, quoted in \citealp{paris2000}]{salas1992}. We use a version written so that each clause becomes a term in the model.
\begin{definition}[Team]
\label{def:team}
A \emph{team} is two or more agents who share a goal, whose actions affect each other's outcomes, and who adapt to each other over time.
\end{definition}
We write \emph{human--agent team} for a person working with any artificial partner, a robot or an AI system, and use human--robot or human--AI team when the kind of partner matters. Our central claim is that a human--AI team is two learners adapting to each other, and that their joint adaptation need not behave like one learner descending one loss. Each learner acts on a mental model of the other, an internal account of how the partner's actions affect the shared task \citep{rousemorris1986}. Human factors research has long held that teams coordinate well when their members share accurate mental models of the task and of each other \citep{cannonbowers1993,mathieu2000}. We give that idea a dynamical form for teams in which both partners learn. When their models of each other disagree, or when their goals differ and their models of the task let their actions interact, the joint update acquires a rotational component, a curl. When the disagreement is large enough, the team circles around the point where the team would settle, and with large step sizes the circling grows. With small enough steps, such a team settles at an equilibrium set by its two wrong models. With larger step sizes, the circling stops only when something changes: the models, the step sizes, or the update rules. We hypothesize that the change is sometimes that one partner gives something up, which we call capitulation.

\begin{definition}[Capitulation]
A team \emph{capitulates} when, in response to an unresolved disagreement, a partner stops adapting (e.g., $\eta_h = 0$), stops responding to the other (e.g., $\rho_r = 0$), or abandons its own goal. Settling alone does not show capitulation, and capitulation need not let the team settle at the step sizes it used before. Agreed delegation and negotiated reconciliation are not, by themselves, capitulation.
\end{definition}
Capitulation differs from reconciliation. Partners may share a goal intrinsically, or may start with different goals and agree on one goal through negotiation. A team that reconciles its goals while both partners keep adapting, with their models of each other intact, has not capitulated.

Our central hypothesis is that some human--AI teams that appear to have settled might actually have capitulated; how common such capitulation is remains unknown. The argument for this hypothesis has five parts, or theses, each of which concerns one part of the team update derived in \cref{sec:model,sec:pullcurl}, or how that update is evaluated.
\begin{enumerate}[label=\arabic*.]
  \item \textbf{Coupling.} Each partner's best action depends on the other's. When neither partner's best action depends on the other's, the updates contain no reciprocal response and have no curl, although the task itself may still require coordination.
  \item \textbf{Adaptation.} Each partner adapts in steps whose size and noise are set by human factors on one side and by the learning algorithm on the other.
  \item \textbf{Misalignment.} When the partners model each other differently, the team update acquires a rotational component, which we call the curl. Enough curl makes the team circle.
  \item \textbf{Repair and settling.} Model repair, settling, and continued responsiveness are distinct. A correction that the robot alone applies to its update can let a circling team settle at larger step sizes without repairing either model or freezing the human.
  \item \textbf{Evaluation.} The final object position does not, in general, show whether both partners kept adapting, so evaluation has to measure how the team adapted.
\end{enumerate}

\begin{figure}[t]
  \centering
  \includegraphics[width=0.52\linewidth]{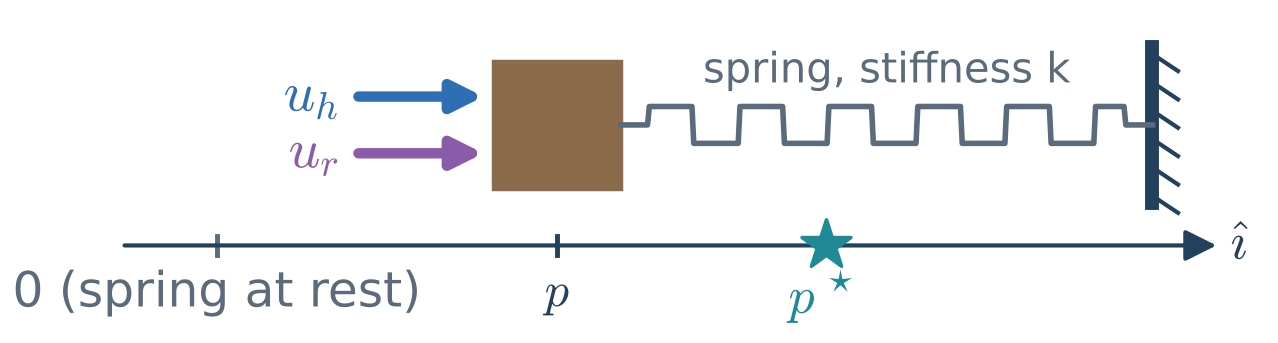}\hfill
  \includegraphics[width=0.44\linewidth]{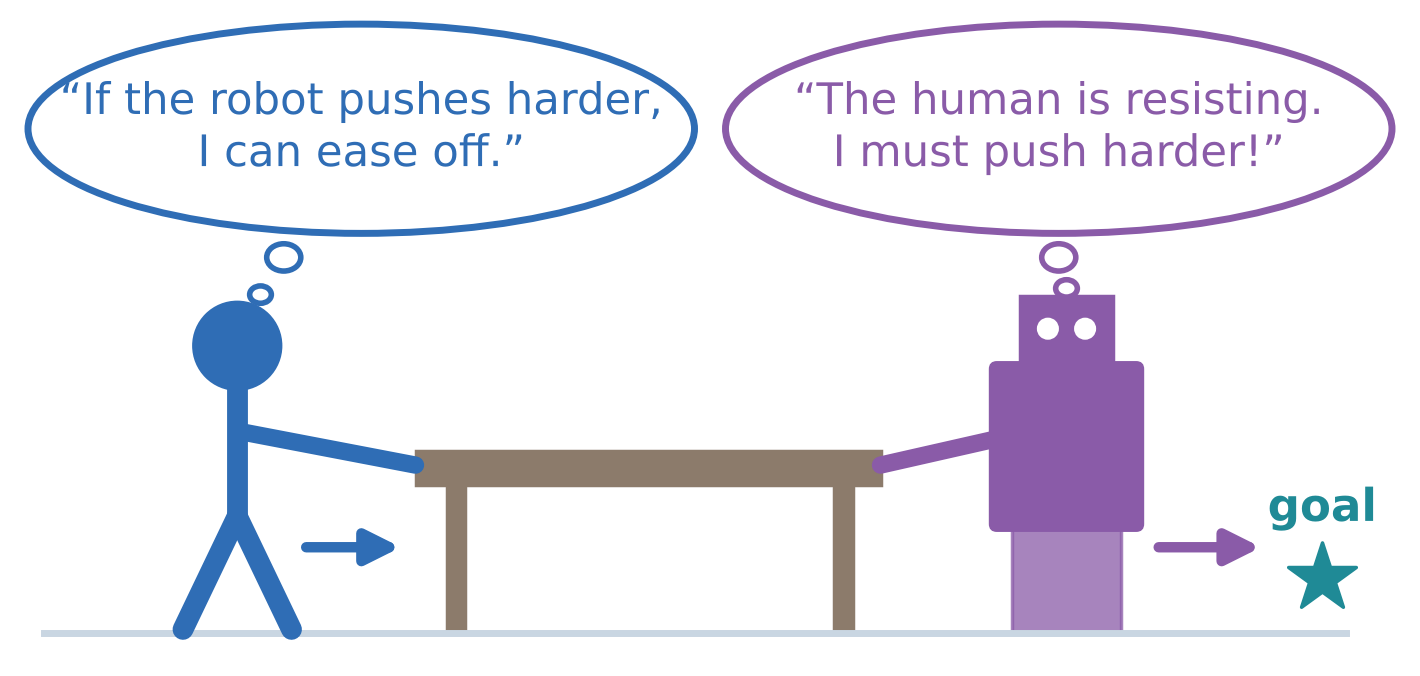}
  \caption{The pushing team, our running example. Left: both partners push along one line; a spring of stiffness, $k$, in newtons per meter, turns their total push, in newtons, into a steady-state position, $p$, in meters; both want the object at the goal, $\ps$. Right: when the robot misreads the human, each partner has a different mental model of what the other is doing. Both panels are illustrations drawn with plotting code; neither panel plots data.}
  \label{fig:setup}
\end{figure}

We use the simplest model in which all five parts appear: two partners pushing one physical object along a line, each adjusting its push by gradient descent on its own loss (\cref{sec:model}). \Cref{fig:setup} shows this running example. A human and a robot push a block that rests on a spring, and both want the block at the same goal. The robot misreads the human and treats the human's guiding push as resistance, so the two partners hold different mental models of each other's push. The model is deliberately minimal: linear, two-player, and with both partners updating at the same time. These three choices make every result exact and every quantity physical, with units. We expect the mechanism these choices expose, curl arising from disagreement between two learners' models of each other, to persist without these choices, and \cref{sec:open} lists what must be shown.

The split of a game's Jacobian into a symmetric and an antisymmetric part comes from the learning-in-games literature \citep{balduzzi2018}. We apply that split to a human--agent team, trace the antisymmetric part to the partners' models of each other, and ask what the split implies for how teams settle and how teams are evaluated. \Citet{balduzzi2018} use the split to correct learning in general differentiable games, whose players may cooperate or compete. We go beyond that work in three ways. First, we trace the antisymmetric part to the partners' mental models of each other in a team whose partners share a goal. Second, because only the robot's update is under the designer's control, we analyze a one-sided correction derived from symplectic gradient adjustment and derive when that correction relaxes the condition on the step sizes for settling (\cref{prop:curlaware}). Third, we propose a model-dependent diagnostic that estimates the terms of the split from interaction logs under stated assumptions (\cref{sec:index}). \Cref{sec:related} places the paper among five bodies of prior work.

This paper makes five contributions.
\begin{enumerate}[label=C\arabic*.]
  \item A physical model of a co-adapting human--agent team, with units, built from a definition of a team whose clauses map one to one onto terms of the model (\cref{sec:model}).
  \item A split of the team's joint update into a \emph{pull} toward equilibrium and a \emph{curl} that pushes the team sideways. The curl is zero exactly when the two couplings are equal. In the pushing task, each coupling is that partner's model weight divided by the stiffness, so the curl is zero exactly when the two partners model each other in the same way. Different goals do not change this result, because the pushes add (Thesis~3). Equal models need not be correct models. The disagreement between their models drops out of the pull, the only term that removes energy. We also give the exact condition under which small step sizes let the team settle, in which the curl helps at small step sizes and hurts at large ones (\cref{sec:pullcurl,sec:energy}).
  \item Five theses, including a conditional result for a correction that the agent alone applies, which lets a circling team settle at larger step sizes without repairing either model, and a counterexample showing that the final object position does not identify whether both partners kept adapting (\cref{sec:theses}).
  \item A proposed teaming index, together with the model and the assumptions under which the index can be estimated from interaction logs; possible connections to published findings; and four questions for experiments with people (\cref{sec:theses,sec:measure,sec:predictions}).
  \item Open-source code, under the MIT license, at \url{https://github.com/CORE-Robotics-Lab/teaming-without-capitulation}, that computes the teaming index from an interaction log, reproduces the simulated results of \cref{tab:index} and of the categorical example in \cref{app:index}, and regenerates every figure in the paper.
\end{enumerate}

\section{Related work}
\label{sec:related}

Research on multi-agent learning has established that several learners adapting at once need not behave like one learner descending one loss. \citet{candogan2011} decompose finite games into potential, harmonic, and nonstrategic components. For differentiable games, \citet{balduzzi2018} and \citet{letcher2019} split the game Jacobian into a symmetric part and an antisymmetric part. Under the symmetric part, the players act locally as if they shared one objective, and the antisymmetric part makes their updates rotate. Simultaneous learners can cycle indefinitely under specific regularized-learning dynamics \citep{mertikopoulos2018}, and gradient-based learners can settle at stationary points that are not local Nash equilibria \citep{mazumdar2020}. Proposed remedies include looking ahead before stepping \citep{korpelevich1976}, anticipating how the other learners will respond \citep{foerster2018}, and adding a correction built from the antisymmetric part of the game Jacobian \citep{balduzzi2018}. These remedies apply to general differentiable games, including pairings of a learner that applies a correction with a learner that does not \citep{foerster2018}. Much of this literature studies the rotation in games whose players have conflicting interests. We show that the same rotation arises between partners who share a goal but hold different mental models of each other. We then study a specific human--agent setting in which only the robot's update is under the designer's control, and derive when the robot's one-sided correction relaxes the condition on the step sizes for settling.

Research on human--robot and human--AI coordination has mostly asked how to build an agent that models its human partner well. Robots that learn from people \citep{bajcsy2017}, plan around their effect on people \citep{sadigh2016}, identify a person's control law \citep{li2019}, train with learned models of human behavior \citep{carroll2019}, or train with diverse artificial partners and no human data \citep{strouse2021} all improve one side of the team. Game-theoretic accounts of physical interaction \citep{jarrasse2012} and models of how people adapt to robots \citep{nikolaidis2017ijrr} recognize that the person adapts as well. Cooperative inverse reinforcement learning goes further and casts the person as a teacher who already knows the objective \citep{hadfield2016}. A common simplification is that one partner is either fixed or already right. We study teams in which both partners keep learning while both mental models may be wrong, and we ask how that changes where and how the team settles.

Research on automation has shown that people misuse and disuse automation, that designers can abuse automation \citep{parasuraman1997}, and that trust shapes how much people rely on systems they cannot fully understand \citep{lee2004}. A human and a machine complement each other only under specific conditions \citep{steyvers2022}. This literature distinguishes trust, an attitude, from reliance, a behavior, and analyzes how both change through interaction with automation \citep{lee2004}. We complement those accounts with a two-learner model in which the agent's response to the human enters the stability analysis as much as the human's response to the agent (\cref{sec:update}). We also show that the final object position alone does not reveal whether both partners kept adapting (\cref{sec:theses}).

Human factors research has long held that teams coordinate well when their members share accurate mental models, internal accounts of the task and of each other that let each member anticipate the others \citep{rousemorris1986,cannonbowers1993}. Empirical work supports this view: convergent mental models predict team process and performance \citep{mathieu2000}, and the benefit of sharing team mental models depends on the quality of those models \citep{mathieu2005}. Practices that build shared models, such as cross-training, carry over to human--robot teams \citep{nikolaidis2013}, and established methods measure team knowledge \citep{cooke2000}. Most of this work measures mental models at a few points in time and relates the measurements to outcomes. We give the construct a dynamical form, in which disagreement between two mental models creates curl and a model that is shared but inaccurate lets the team settle at the wrong place.

A growing literature argues that humans and AI systems shape each other continuously, at the scale of society \citep{pedreschi2025} and within a single human--robot pair through two-way communication \citep{yuan2022}. We study this loop inside one team of two partners, and we ask whether both partners keep adapting as the loop settles.

Existing work models mutual adaptation and interactive control \citep{jarrasse2012,nikolaidis2017ijrr,li2019}. The mathematics of \cref{sec:pullcurl,sec:energy} is standard for differentiable games. Our contribution is the mapping, in a minimal model, from disagreement between the partners' models of each other's action effects to curl, together with the robot-only correction and the consequences for measuring human--agent teams.

\section{A minimal model of a co-adapting team}
\label{sec:model}

The three clauses of \cref{def:team} map onto the shared goal, $\ps$ (\cref{sec:losses}), the interdependence of the actions, which the physics, $1/k$, sets and each partner's model, $w$, represents, so that the coupling, $\rho$, measures the behavioral response (\cref{sec:update}), and the step sizes, $\eta$ (\cref{sec:strategy}). We hold teams to a further standard: a good team does better than its best member alone. We use \emph{teaming} for a process rather than a finished state: following \citet{edmondson2012}, teaming is a dynamic activity in which partners learn and act at the same time. Ad hoc teamwork, in which an agent must collaborate with unfamiliar teammates without prior coordination \citep{stone2010}, motivates the case of partners who start with untested models of each other. We study the subclass in which both partners keep adjusting through those models. The analysis covers that start and also established teams whose partners keep adapting.

Prior work studies several kinds of human--agent team, which differ in who adapts to whom. In decision support, people accept or reject an AI's recommendations \citep{bansal2021}. In physical collaboration, a robot can identify the person's control law within a differential-game model of mutual adaptation \citep{li2019}. A robot can learn the person's objective from physical corrections \citep{bajcsy2017} or from demonstrations combined with natural-language feedback \citep{chen2025elemental}, and a language model responds to a user's stated views over a conversation \citep{sharma2024}.

\subsection{Physics}
\label{sec:physics}
A human and a robot push one object along a line, the $\hat{\imath}$ direction (\cref{fig:setup}). The human pushes with force, $u_h$, and the robot pushes with force, $u_r$, both in newtons. The object rests on a spring whose stiffness, $k$, is in newtons per meter. At steady state, when the object has stopped moving, the spring force balances the two pushes, as shown in \cref{eq:physics}.
\begin{equation}
  k\,p = u_h + u_r
  \label{eq:physics}
\end{equation}
In this equation, the object's position, $p$, is in meters and is measured from the spring's rest point.
\so{The physics is shared and linear: each newton of either push moves the object $1/k$ meters, whatever the other partner is doing.}

\subsection{Models of each other}
Each partner predicts where the object will end up with its own model of how the other's push moves the object, as shown in \cref{eq:modelh,eq:modelr}.
\par\vspace{-0.5\baselineskip}
\noindent\begin{minipage}{0.48\linewidth}
\begin{equation}
   \hat p_h = \frac{u_h + w_h\,u_r}{k} \label{eq:modelh}
\end{equation}
\end{minipage}\hfill
\begin{minipage}{0.48\linewidth}
\begin{equation}
   \hat p_r = \frac{w_r\,u_h + u_r}{k} \label{eq:modelr}
\end{equation}
\end{minipage}
\par\vspace{0.25\baselineskip}\noindent In these equations, the human's weight on the robot's push, $w_h$, and the robot's weight on the human's push, $w_r$, are dimensionless. Correct models have $w_h = w_r = 1$. In human factors terms, $w_h$ is the human's mental model of the robot, and $w_r$ is the robot's model of the human \citep{rousemorris1986}. In this minimal model, we operationalize a shared mental model as agreement of the two weights, $w_h = w_r$, and an accurate shared mental model as both weights equal to one. This scalar criterion is narrower than the compatible expectations that shared-mental-model research describes \citep{cannonbowers1993}. Within each analysis, the weights stay fixed: we assume that partners revise their models of each other more slowly than they adjust their pushes. The main analysis therefore compares teams with fixed weights, and \cref{sec:theses} compares changes to the models or to the update rules.
\begin{workedexample}{Running example.}
Throughout the paper, our running example is a robot that misreads the human, $w_r = -2$, while the human's model is correct, $w_h = 1$. This robot treats the human's guiding push as resistance twice as strong as the human's push actually is. The stiffness is $k = 1$\,N/m, the effort weight is $\lambda = 0.1$\,m/N, and the goal is $\ps = 1$\,m, so both partners have the steepness, $d = 1.1$\,m/N, defined in \cref{sec:update}.
\end{workedexample}

\so{The two partners share the physics and differ only in $w_h$ and $w_r$, that is, in how each reads the other's push.}

\subsection{Losses}
\label{sec:losses}
Both partners want the object at the goal, $\ps$, and both pay for effort, as shown in \cref{eq:lossh,eq:lossr}.
\par\vspace{-0.5\baselineskip}
\noindent\begin{minipage}{0.48\linewidth}
\begin{equation}
  f_h = \frac{k}{2}\,(\hat p_h - \ps)^2 + \frac{\lambda}{2}\,u_h^2 \label{eq:lossh}
\end{equation}
\end{minipage}\hfill
\begin{minipage}{0.48\linewidth}
\begin{equation}
  f_r = \frac{k}{2}\,(\hat p_r - \ps)^2 + \frac{\lambda}{2}\,u_r^2 \label{eq:lossr}
\end{equation}
\end{minipage}
\par\vspace{0.25\baselineskip}\noindent 
In these equations, the losses, $f_h$ and $f_r$, are in joules, because $k(\hat p - \ps)^2$ has units of (N/m) times m$^2$, and the effort cost, $\lambda$, is in meters per newton. The partners share the goal, $\ps$, but not the whole objective: each partner's loss counts only that partner's own effort. The two objectives therefore differ even with correct models. The correct-model equilibrium of \cref{sec:update}, 0.476\,N per partner, is not the pair of pushes that minimizes the total loss, $f_h + f_r$, which is 0.488\,N per partner, because neither partner counts the benefit of its push to the other's loss. The difference in effort terms creates no curl, because each effort term depends only on that partner's own push (Thesis~3).

\subsection{Strategy}
\label{sec:strategy}
The loss of a partner sets what the partner wants, and the strategy sets how the partner changes its push. Each partner takes one step down the slope of its own loss each round, as shown in \cref{eq:steph,eq:stepr}.
\par\vspace{-0.5\baselineskip}
\noindent\begin{minipage}{0.48\linewidth}
\begin{equation}
  \Delta u_h = -\eta_h\,\frac{\partial f_h}{\partial u_h} \label{eq:steph}
\end{equation}
\end{minipage}\hfill
\begin{minipage}{0.48\linewidth}
\begin{equation}
  \Delta u_r = -\eta_r\,\frac{\partial f_r}{\partial u_r} \label{eq:stepr}
\end{equation}
\end{minipage}
\par\vspace{0.25\baselineskip}\noindent 
In these equations, the slope, $\partial f/\partial u$, is in meters and the step size, $\eta$, is in newtons per meter, so the change in push, $\Delta u$, is in newtons. The gradient step is a modeling choice, not a claim that people compute gradients. The gradient step is the simplest form of incremental adjustment, which suits a partner with limited computational ability \citep{simon1955} who corrects a little each round instead of computing a best response. Attention, workload, fatigue, and trust then set the parameters of the human's update (\cref{sec:adaptation}), and \cref{sec:limits} states what the results need from this assumption. Neither partner sees the other's loss; each follows only its own slope.
\so{Each partner on its own is the standard single learner descending its own loss. The team is two such learners updating at the same time.}

\subsection{The team update}
\label{sec:update}
Differentiating each loss with respect to the partner's own push, with $\partial \hat p_h/\partial u_h = \partial \hat p_r/\partial u_r = 1/k$, gives the two slopes in \cref{eq:gh,eq:gr}.
\begin{align}
  g_h &\equiv \frac{\partial f_h}{\partial u_h} = (\hat p_h - \ps) + \lambda u_h
       = \Big(\tfrac{1}{k} + \lambda\Big) u_h + \tfrac{w_h}{k}\,u_r - \ps \label{eq:gh}\\
  g_r &\equiv \frac{\partial f_r}{\partial u_r} = (\hat p_r - \ps) + \lambda u_r
       = \tfrac{w_r}{k}\,u_h + \Big(\tfrac{1}{k} + \lambda\Big) u_r - \ps \label{eq:gr}
\end{align}
In these equations, each loss is in joules and each push in newtons, so each slope is in joules per newton, which is meters. Each slope is the distance by which the partner expects the object to miss the goal, plus an effort term, $\lambda u$, also in meters. Collecting the pushes, $\uvec = (u_h, u_r)$, and the slopes, $\gvec = (g_h, g_r)$, the second derivatives of the two losses form the matrix in \cref{eq:J}, and the team update follows in \cref{eq:gvec,eq:teamupdate}.
\begin{equation}
  J = \begin{bmatrix} \dfrac{\partial^2 f_h}{\partial u_h^2} & \dfrac{\partial^2 f_h}{\partial u_h\,\partial u_r} \\[10pt] \dfrac{\partial^2 f_r}{\partial u_r\,\partial u_h} & \dfrac{\partial^2 f_r}{\partial u_r^2} \end{bmatrix}
    = \begin{bmatrix} \tfrac1k + \lambda & \tfrac{w_h}{k} \\[4pt] \tfrac{w_r}{k} & \tfrac1k + \lambda \end{bmatrix}
    = \begin{bmatrix} d_h & \rho_h \\[4pt] \rho_r & d_r \end{bmatrix}
  \label{eq:J}
\end{equation}
In this equation, the middle matrix differentiates \cref{eq:gh,eq:gr} once more, and the right matrix names its entries. The \emph{steepness}, $d_h = d_r = d = 1/k + \lambda$, is how fast a partner's slope grows with its own push. The \emph{couplings}, $\rho_h = w_h/k$ and $\rho_r = w_r/k$, are how fast a partner's slope changes with the other's push. All four entries are in meters per newton.
\par\vspace{-0.5\baselineskip}
\noindent\begin{minipage}{0.48\linewidth}
\begin{equation}
  \gvec = J\,\uvec - \ps\,\vec{1} \label{eq:gvec}
\end{equation}
\end{minipage}\hfill
\begin{minipage}{0.48\linewidth}
\begin{equation}
  \Delta\uvec = -\etab\,\gvec \label{eq:teamupdate}
\end{equation}
\end{minipage}
\par\vspace{0.25\baselineskip}\noindent 
In these equations, $J$ is the game Jacobian, the Jacobian of the two slopes with respect to the two pushes; $\vec 1 = (1, 1)$; and the step-size matrix, $\etab = \mathrm{diag}(\eta_h, \eta_r)$, holds each partner's step size. \Cref{app:model} checks, one step at a time, that the first row of \cref{eq:gvec} is the human's slope, \cref{eq:gh}.
\so{Each partner's step is driven by its own push, through $d$, and by its partner's push, through $\rho$; the two couplings come from two different models.}

The \emph{equilibrium}, $\bar u = (\bar u_h, \bar u_r)$, is the pair of pushes at which both slopes are zero. Setting both rows of \cref{eq:gvec} to zero and solving by substitution gives \crefrange{eq:eq4}{eq:equil}; \cref{app:model} carries out the substitution one step at a time.
\par\vspace{-0.5\baselineskip}
\noindent\begin{minipage}{0.35\linewidth}
\begin{equation}
  \bar u_r = \frac{\ps\,(d_h - \rho_r)}{d_h d_r - \rho_h \rho_r} \label{eq:eq4}
\end{equation}
\end{minipage}\hfill
\begin{minipage}{0.35\linewidth}
\begin{equation}
  \bar u_h = \frac{\ps\,(d_r - \rho_h)}{d_h d_r - \rho_h \rho_r} \label{eq:eq3}
\end{equation}
\end{minipage}\hfill
\begin{minipage}{0.25\linewidth}
\begin{equation}
  J\,\bar u = \ps\,\vec 1 \label{eq:equil}
\end{equation}
\end{minipage}
\par\vspace{0.25\baselineskip}\noindent 
In these equations, the shared denominator, $d_h d_r - \rho_h \rho_r$, must not be zero. If the denominator were zero, the two partners' zero-slope lines would be parallel, so the team would have either no equilibrium or a whole line of equilibria, and neither push would be pinned down. The third equation, \cref{eq:equil}, states both zero-slope conditions as one matrix equation. The equilibrium, $\bar u$, is the point at which each partner is satisfied under its own model. With correct models, $w_h = w_r = 1$, the equilibrium is the \emph{correct-model equilibrium}. We write $\bar u$ rather than a starred symbol because $\bar u$ is where the team stops, right or wrong; the goal, $\ps$, is not reached even with correct models, because the effort cost holds both partners back.
With correct models, $w_h = w_r = 1$, \cref{eq:eq3,eq:eq4} yield the correct-model equilibrium, $\bar u_h = \bar u_r = 0.476$\,N. With the robot's misreading of the human, $w_r = -2$, \cref{eq:eq3,eq:eq4} yield $\bar u = (0.031, 0.966)$\,N, which differs from the correct-model equilibrium.

Substituting $\ps\vec 1 = J\bar u$ from \cref{eq:equil} into \cref{eq:gvec} rewrites the slopes in terms of the \emph{deviation from equilibrium}, $\uvec - \bar u$, or \emph{deviation} for short: how far each push is from its equilibrium value, in newtons. \Cref{eq:ggap} gives the result, and \cref{app:model} shows the steps.
\begin{equation}
  \gvec = J\,(\uvec - \bar u) \label{eq:ggap}
\end{equation}
In this equation, the human's row reads $g_h = d_h (u_h - \bar u_h) + \rho_h (u_r - \bar u_r)$. Both slopes are zero exactly at $\bar u$. All pushes in this paper are absolute pushes; the deviation appears wherever the distance from equilibrium matters.

\begin{figure}[t]
  \centering
  \includegraphics[width=0.74\linewidth]{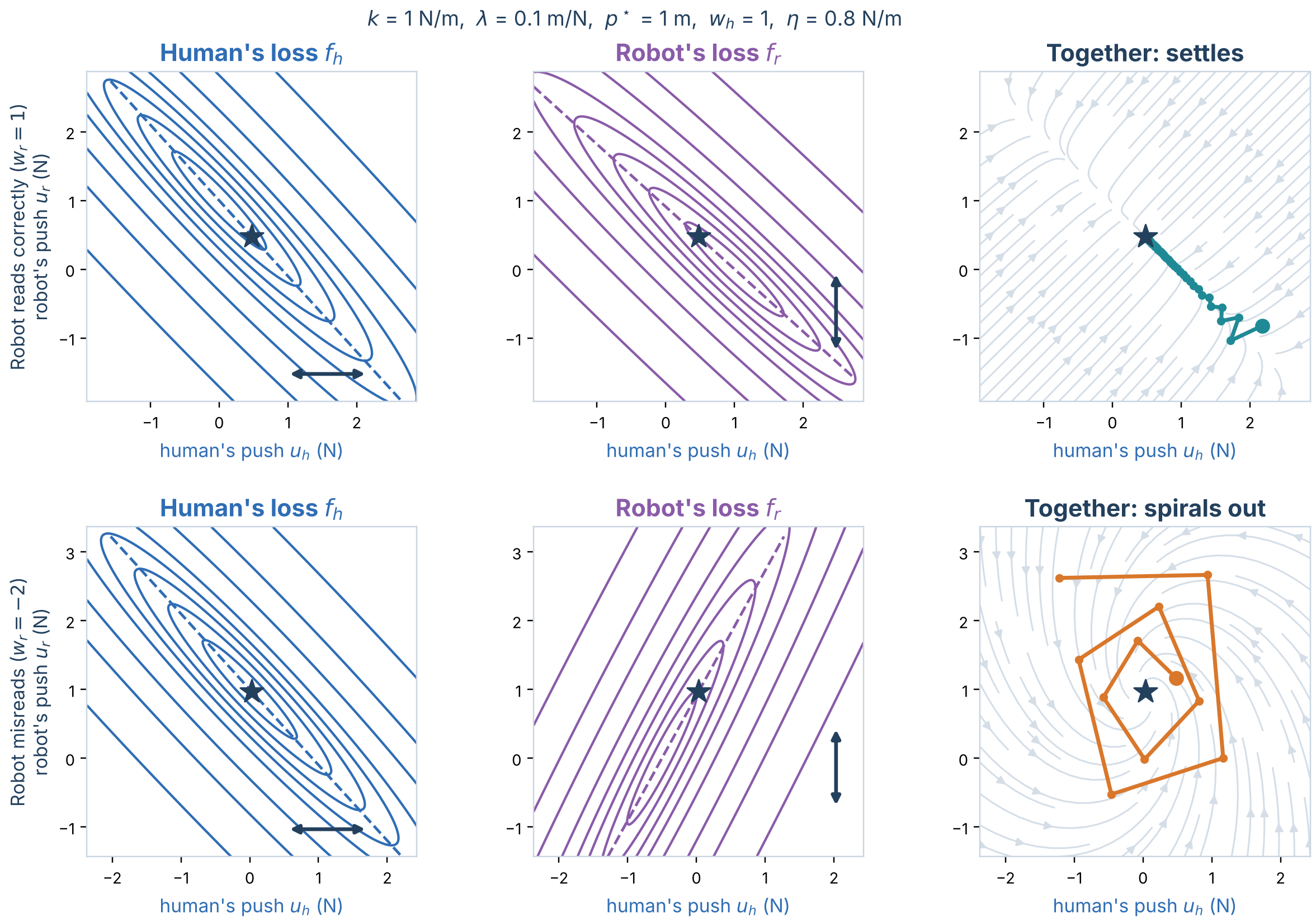}
  \caption{Each partner's loss over the space of choices, $(u_h, u_r)$, in absolute pushes, with $k = 1$, $\lambda = 0.1$, $\ps = 1$, $w_h = 1$, and $\eta = 0.8$. Arrows show the direction each partner controls; dashed lines mark each partner's best response, where that partner's own slope is zero; $\star$ marks the equilibrium, where the two best responses meet. Top row: the ideal team, in which the robot models the human correctly ($w_r = 1$); simultaneous gradient steps settle. Bottom row: the running example, in which the robot misreads the human ($w_r = -2$); the same steps spiral out. The script that generates this figure is available at \url{https://github.com/CORE-Robotics-Lab/teaming-without-capitulation}.}
  \label{fig:bowls}
\end{figure}

\Cref{fig:bowls} shows each partner's loss over the space of choices, $(u_h, u_r)$. Each partner controls only one direction, shown by the arrow. The dashed line marks where that partner's own slope is zero, which is the partner's best response to the other's push, and the equilibrium, $\star$, is where the two dashed lines cross. With correct models, simultaneous steps settle at $\star$. When the robot misreads the human, the robot's loss is tilted differently, and the same steps spiral away from $\star$.

\section{Pull and curl}
\label{sec:pullcurl}

\subsection{Splitting the team update}
Every square matrix is the sum of a symmetric part and an antisymmetric part, and \citet{balduzzi2018} apply this split to the game Jacobian. \Citeauthor{balduzzi2018} relate the symmetric component to potential games and the antisymmetric component to what the same authors call Hamiltonian games. The pull and the curl defined below are these two components. In a team, the pull draws the partners toward equilibrium, and the curl pushes the partners sideways. We split the game Jacobian rather than the update, because unequal step sizes change the update's own rotation; the energy of \cref{sec:energy} divides by the step sizes to undo that change. For the team, the two parts are given in \crefrange{eq:S}{eq:a}.
\begin{align}
  S &= \tfrac12\,(J + J^\top) = \begin{bmatrix} d_h & \tfrac{\rho_h + \rho_r}{2} \\ \tfrac{\rho_h + \rho_r}{2} & d_r \end{bmatrix} \label{eq:S}\\
  A &= \tfrac12\,(J - J^\top) = a \begin{bmatrix} 0 & 1 \\ -1 & 0 \end{bmatrix} \label{eq:A}\\
  a &= \frac{\rho_h - \rho_r}{2} = \frac{w_h - w_r}{2k} \label{eq:a}
\end{align}
In these equations, $S$ is the \textcolor{tealc}{\textbf{pull}}: a symmetric matrix whose off-diagonal entry is the average of the two couplings, $\bar\rho = \tfrac12(\rho_h + \rho_r)$, in meters per newton, and a shared bowl when $S$ is positive definite (\cref{eq:pdcond}). $A$ is the \textcolor{orangec}{\textbf{curl}}, and its size, $a$, in meters per newton, is half the difference between the two couplings. Both $S$ and $A$ are in meters per newton, like $J$. The curl pushes at right angles to the direction toward $\bar u$. To see why, multiply the curl part of the slopes, $A(\uvec - \bar u) = \big(a(u_r - \bar u_r),\ -a(u_h - \bar u_h)\big)$, by the deviation, as shown in \cref{eq:orth}.
\begin{equation}
   (\uvec - \bar u)^\top A\,(\uvec - \bar u) = a(u_h - \bar u_h)(u_r - \bar u_r) - a(u_r - \bar u_r)(u_h - \bar u_h) = 0
  \label{eq:orth}
\end{equation}
In this equation, the two products are equal and opposite, so the curl part of the slopes has no component along the deviation.

\so{The pull is set by the sum of the two couplings; the curl is set by their difference.}

To see why we call $A$ the curl, treat the two slopes as a vector field, $\gvec(\uvec) = (g_h, g_r)$, over the pushes. The curl of this field is given in \cref{eq:curl}.
\begin{equation}
  \nabla\times\gvec = \frac{\partial g_r}{\partial u_h} - \frac{\partial g_h}{\partial u_r} = \rho_r - \rho_h = -2a
  \label{eq:curl}
\end{equation}
In this equation, the curl of the slope field, $\nabla\times\gvec$, in meters per newton, measures how much the field rotates. \Cref{eq:curl} implies the chain of equivalences in \cref{eq:nocurl}.
\begin{equation}
  A = 0 \iff \nabla\times\gvec = 0 \iff \rho_h = \rho_r \iff w_h = w_r
  \label{eq:nocurl}
\end{equation}
In this equation, the last equivalence uses $\rho_h = w_h/k$ and $\rho_r = w_r/k$ from \cref{eq:J}.
\so{When the two couplings are equal, the slope field has no curl, so the field is the gradient of a single shared function. The team is then a \emph{potential game}, a game in which every player descends the same function. When the couplings differ, no shared function exists.}

\subsection{Curl measures misalignment, not error}
Suppose both partners hold the same wrong mental model of each other, $w_h = w_r \neq 1$; for example, each partner believes that the other's push has half its true effect. The two couplings are then equal, so $A = 0$ by \cref{eq:a}: the two partners descend one shared surface and nothing circles. When that surface is a bowl and the steps are small enough, the partners settle together, but away from the correct-model equilibrium. Human factors research draws the same line between how shared teammates' mental models are and how accurate the models are \citep{mathieu2005}; the curl measures how shared the two models are, not how accurate either model is. In the pushing task the partners share the goal, so the curl comes only from their models. Thesis~3 (\cref{sec:theses}) shows that misaligned goals also create curl when the partners' models of the task let their actions interact. In general, the curl therefore measures misalignment between the partners, in their models of each other or in their goals, and not the error of either partner. Three consequences follow for measuring teams.
\begin{enumerate}[label=\arabic*.]
  \item \textbf{Measure the two models as a pair.} How wrong each partner's model is, measured one partner at a time, does not predict circling; when $\eta_h d_h = \eta_r d_r$, the signs of the two couplings do (\cref{lem:circle}).
  \item \textbf{Settling is not evidence of correct models.} A team can settle, without circling, at the equilibrium that two equally wrong models produce, which differs from the correct-model equilibrium. Settling alone establishes neither agreement nor accuracy of the partners' models, because a team whose models disagree also settles when its steps are small enough (\cref{lem:settle}). In the pushing task, zero curl establishes equal weights, but settling does not establish zero curl.
  \item \textbf{Repairing one side can create curl.} Suppose both partners discount the other's push by half, $w_h = w_r = 0.5$, so $a = 0$ by \cref{eq:a}. If the robot alone repairs its model, so that $w_r = 1$, then $a = (0.5 - 1)/(2k) = -0.25/k$. The one-sided repair therefore creates curl where there was none. The repaired team's two couplings still have the same sign, so the team does not circle (\cref{lem:circle}), and the curl shows up only in an estimate of $a$ from logs, which question Q3 of \cref{sec:open} would test.
\end{enumerate}

\section{When does a team settle?}
\label{sec:energy}

\subsection{The curl never helps the pull}
We track the team's \emph{energy}, $E = (u_h - \bar u_h)^2/\eta_h + (u_r - \bar u_r)^2/\eta_r$, in joules: a weighted squared distance from the equilibrium, $\bar u$, that is, a weighted size of the deviation, $\uvec - \bar u$. Each partner has its own step size, because Thesis~2 expects the partners to adapt at different rates, and a prime marks the next round. \Cref{app:energy} derives, one step at a time, the energy after one round, shown in \cref{eq:energy,eq:e7}.
\begin{align}
  E' &= E - \underbrace{2P}_{\text{\textcolor{tealc}{pull}}} + \underbrace{\eta_h g_h^2 + \eta_r g_r^2}_{\text{\textcolor{orangec}{overshoot}}} \label{eq:energy}\\
  P &= d_h (u_h - \bar u_h)^2 + d_r (u_r - \bar u_r)^2 + (\rho_h + \rho_r)(u_h - \bar u_h)(u_r - \bar u_r) \label{eq:e7}
\end{align}
In these equations, the pull term, $P$, in joules, removes energy wherever $P$ is positive, and the overshoot, which is never negative and grows with the step sizes, adds energy. Only the sum $\rho_h + \rho_r$ appears in $P$; the difference, which sets the curl (\cref{eq:a}), cancels. A disagreement between the partners therefore never helps the pull: the curl only pushes the team sideways, and the curl alone makes every round add energy (\cref{app:energy}).

A simple, sufficient test for settling follows. When the pull matrix, $S$, is positive definite, $P$ is positive for every deviation other than zero, so small enough steps lower the energy on every round. \Cref{app:energy} shows that $S$ is positive definite exactly when the condition in \cref{eq:pdcond} holds.
\begin{equation}
  d_h > 0 \quad\text{and}\quad d_h d_r - \bar\rho^2 > 0
  \label{eq:pdcond}
\end{equation}
In this equation, the product of the partners' responses to their own pushes, $d_h d_r$, must outweigh the square of the average response to the other's push, $\bar\rho^2$; with equal steepness, $d$ must outweigh $|\bar\rho|$. The test is sufficient but not necessary, and \cref{sec:eigen} gives the exact test.

\subsection{Why eigenvalues decide whether a team settles}
\label{sec:eigen}
\Cref{eq:teamupdate,eq:ggap} combine into one round of the team update, as shown in \crefrange{eq:r1}{eq:round}.
\begin{alignat}{2}
  &\steplab{Team update} & \uvec' - \uvec &= -\etab\,\gvec \label{eq:r1}\\
  &\stepnote{write $\Delta\uvec$ in \eqref{eq:teamupdate} as the new pushes minus the old} & & \notag\\[4pt]
  &\steplab{Substitute the slopes} & \uvec' - \uvec &= -\etab J\,(\uvec - \bar u) \label{eq:r2}\\
  &\stepnote{substitute \eqref{eq:ggap} into \eqref{eq:r1}} & & \notag\\[4pt]
  &\steplab{Add the deviation} & \uvec' - \bar u &= (\uvec - \bar u) - \etab J\,(\uvec - \bar u) \label{eq:r3}\\
  &\stepnote{add $\uvec - \bar u$ to both sides of \eqref{eq:r2}} & & \notag\\[4pt]
  &\steplab{Factor} & \uvec' - \bar u &= (I - \etab J)\,(\uvec - \bar u) \label{eq:round}\\
  &\stepnote{factor $\uvec - \bar u$ out of the right side of \eqref{eq:r3}} & & \notag
\end{alignat}
In these equations, $\uvec'$ is the pair of pushes after the round, in newtons, and $I$ is the $2 \times 2$ identity matrix. \Cref{eq:Rdef} names the matrix in \cref{eq:round}.
\begin{equation}
   R = I - \etab J
  \label{eq:Rdef}
\end{equation}
In this equation, $R$ is the \emph{one-round matrix}, which has no units: every round multiplies the deviation, $\uvec - \bar u$, by $R$. The multiplication is exact, not an approximation near equilibrium, because the quadratic losses of \cref{sec:model} make every slope a linear function of the pushes. For a general smooth update that depends only on the current pushes, $\uvec' = \mathcal{U}(\uvec)$, the matrix that describes the team near the equilibrium is the derivative of the update, $D\mathcal{U}(\bar u)$ \citep{mazumdar2020}. For the simultaneous gradient steps of \cref{eq:teamupdate} with other smooth losses, $D\mathcal{U}(\bar u) = I - \etab J$, with $J$ evaluated at the equilibrium. If every eigenvalue of $D\mathcal{U}(\bar u)$, defined in step (a) below, has size below one, a team that starts close enough to the equilibrium settles; an eigenvalue of size exactly one leaves the question open.

Every round multiplies the deviation by the same matrix, so whether the team settles depends only on what $R$ does to a deviation when applied again and again. The steps below build the answer one idea at a time; \cref{app:facts} quotes verbatim the textbook facts that the steps and the proofs below use. The rule of step (c) holds for any number of partners; the geometric discussion in steps (b) and (e), and \cref{lem:settle,lem:circle,lem:stepmax}, specialize to two partners, where the trace and the determinant of a $2 \times 2$ matrix make the conditions explicit.
\begin{enumerate}[label=(\alph*)]
  \item \textbf{A matrix stretches and turns.} Multiplying a deviation by $R$ can change both its length and its direction. A direction that $R$ does not turn is called an \emph{eigenvector}: a deviation along an eigenvector only grows, shrinks, or flips to the opposite side of $\bar u$ \citep[Section~5.1]{margalit2019}. The factor by which the deviation grows or shrinks is the \emph{eigenvalue}, $\mu$, which has no units.
  \item \textbf{Three cases.} Because $R$ has real entries, each eigenvalue is either a real number or one of a \emph{conjugate pair}, $\xi + i\zeta$ and $\xi - i\zeta$: two complex numbers with the same real part, $\xi$, and opposite imaginary parts, $\pm\zeta$ \citep[Section~5.5]{margalit2019}. A real eigenvalue belongs to a direction that $R$ does not turn, as in step (a). A conjugate pair means that $R$ turns every deviation on every round: in suitable coordinates, $R$ rotates by an angle, $\theta$, and scales by the size of the pair, $|\mu| = \sqrt{\xi^2 + \zeta^2}$ \citep[Section~5.5]{margalit2019}. In the team's own coordinates, the turn and the change in length can vary from round to round, but the size of the pair still sets the growth or decay over many rounds; this turning is circling. With two partners, $R$ has either two real eigenvalues or one conjugate pair, which gives the three rows of \cref{tab:cases}.
  \item \textbf{The rule.} If a deviation lies along a real eigenvector, then after $n$ rounds the deviation is exactly $\mu^n$ times its starting value, so the deviation shrinks to zero when $|\mu| < 1$. The same rule covers every deviation and complex eigenvalues: repeated multiplication by a matrix drives every vector to zero exactly when every eigenvalue of the matrix has size below one \citep{mit1806powers}. The rule also holds when $R$ has only one direction that $R$ does not turn; \cref{app:facts} gives the two-line argument. The team therefore settles from every starting point exactly when every eigenvalue of $R$ has size below one.
  \item \textbf{From $R$ back to $J$.} Write $J_{\etab} = \etab J$, the game Jacobian with the human's row multiplied by $\eta_h$ and the robot's row multiplied by $\eta_r$; $J_{\etab}$ has no units, and $R = I - J_{\etab}$ by \cref{eq:Rdef}. We write $\mu$ for an eigenvalue of $R$ and $\nu$ for an eigenvalue of $J_{\etab}$. If $\vec v$ is an eigenvector of $J_{\etab}$ with eigenvalue $\nu$, then $R\vec v = \vec v - J_{\etab}\vec v = (1 - \nu)\,\vec v$. The matrices $R$ and $J_{\etab}$ therefore share their eigenvectors, each eigenvalue of $R$ is $\mu = 1 - \nu$, and $R$ turns every deviation exactly when $J_{\etab}$ has complex eigenvalues. With equal step sizes, $J_{\etab}$ reduces to the scalar multiple $\eta J$.
  \item \textbf{Small step sizes.} The matrix $J_{\etab}$ has two eigenvalues, $\nu_1$ and $\nu_2$, so $R$ has two, $\mu_1 = 1 - \nu_1$ and $\mu_2 = 1 - \nu_2$. The argument below applies to each pair separately, so we drop the subscript. Write $\nu = \xi + i\zeta$, with real part $\xi = \mathrm{Re}(\nu)$ and imaginary part $\zeta$, both without units. The squared size of a complex number is the square of its real part plus the square of its imaginary part, which gives \crefrange{eq:mu1}{eq:mu3}.
\begin{alignat}{2}
  &\steplab{Substitute} & \mu &= (1 - \xi) - i\,\zeta \label{eq:mu1}\\
  &\stepnote{substitute $\nu = \xi + i\zeta$ into $\mu = 1 - \nu$} & & \notag\\[4pt]
  &\steplab{Squared size} & |\mu|^2 &= (1 - \xi)^2 + \zeta^2 \label{eq:mu2}\\
  &\stepnote{square the real part and the imaginary part of \eqref{eq:mu1}, and add} & & \notag\\[4pt]
  &\steplab{Expand} & |\mu|^2 &= 1 - 2\xi + (\xi^2 + \zeta^2) \label{eq:mu3}\\
  &\stepnote{multiply out $(1 - \xi)^2$ in \eqref{eq:mu2}} & & \notag
\end{alignat}
In these equations, shrinking both step sizes in the same proportion shrinks $\xi$ and $\zeta$ in that proportion, so $\xi^2 + \zeta^2$ shrinks faster than $2\xi$. For small enough step sizes, $|\mu| < 1$ exactly when $\xi = \mathrm{Re}(\nu) > 0$, so small step sizes let the team settle exactly when every eigenvalue of $J_{\etab}$ has a positive real part.
\end{enumerate}
\begin{table}[h!]
  \centering\small
  \caption{What a real $2 \times 2$ matrix, $R$, can do to a deviation, and when repeated rounds settle. In suitable coordinates, a complex pair rotates and scales; in the team's own coordinates, a single round can lengthen or shorten a deviation even when the pair has size one.}
  \label{tab:cases}
    \begin{tabularx}{\linewidth}{@{}l>{\raggedright\arraybackslash}p{4.2cm}X@{}}
    \toprule
    Eigenvalues of $R$ & Directions not turned & Settles when \\
    \midrule
    Two real numbers & two, or, if the two are equal, one or every direction & both sizes are below one \\
    \midrule
    Complex pair of size one & none & never: a deviation other than zero keeps circling \\
    \midrule
    Complex pair of another size & none & the size is below one: an inward spiral \\
    \bottomrule
  \end{tabularx}
\end{table}

\begin{lemma}[When small step sizes let the team settle]
\label{lem:settle}
Let $d_h > 0$ and $d_r > 0$. When both step sizes are small enough, whatever the ratio between them, the team settles at $\bar u$ from every starting point, that is, the deviation, $\uvec - \bar u$, shrinks to zero, exactly when the condition in \cref{eq:settle} holds (proof below).
\begin{equation}
  d_h d_r - \rho_h \rho_r > 0
  \label{eq:settle}
\end{equation}
\end{lemma}
In this equation, the left side is the determinant of the game Jacobian, $\det(J)$, in square meters per square newton. \emph{Proof of \cref{lem:settle}.} By step (e), small step sizes let the team settle exactly when both eigenvalues of $J_{\etab}$, $\nu_1$ and $\nu_2$, have positive real parts. For a $2 \times 2$ matrix, the trace equals the sum of the two eigenvalues, and the determinant equals the product of those two eigenvalues \citep{mitla8}. By step (b), $\nu_1$ and $\nu_2$ are either both real or a conjugate pair, which gives the two cases in \crefrange{eq:L4c}{eq:L4y}.
\begin{alignat}{2}
  &\steplab{Sum} & \nu_1 + \nu_2 &= \mathrm{tr}(J_{\etab}) = \eta_h d_h + \eta_r d_r > 0 \label{eq:L4c}\\
  &\stepnote{trace = sum of eigenvalues; add the diagonal of $\etab J$, with $\eta_i > 0$ and $d_i > 0$} & & \notag\\[4pt]
  &\steplab{Product} & \nu_1\nu_2 &= \det(J_{\etab}) = \eta_h\eta_r\,(d_h d_r - \rho_h\rho_r) \label{eq:L4d}\\
  &\stepnote{determinant = product of eigenvalues; $\det(\etab J) = \eta_h\eta_r\det(J)$} & & \notag\\[6pt]
  &\steplab{Case I: both real} & \det(J_{\etab}) > 0 &\implies \nu_1\nu_2 > 0 \implies \nu_1 > 0 \ \text{and}\ \nu_2 > 0 \label{eq:L4e}\\
  &\stepnote{by \eqref{eq:L4d}, the two share a sign; both negative would make the sum \eqref{eq:L4c} negative} & & \notag\\[4pt]
  & & \det(J_{\etab}) \leq 0 &\implies \nu_1\nu_2 \leq 0 \implies \nu_1 \leq 0 \ \text{or}\ \nu_2 \leq 0 \label{eq:L4e2}\\
  &\stepnote{by \eqref{eq:L4d}, a product that is not positive has a factor that is not positive} & & \notag\\[4pt]
  &\steplab{Case I result} & & \nu_1 > 0 \ \text{and}\ \nu_2 > 0 \iff \det(J_{\etab}) > 0 \label{eq:L4e3}\\
  &\stepnote{combine \eqref{eq:L4e} and \eqref{eq:L4e2}} & & \notag\\[6pt]
  &\steplab{Case II: conjugate pair} & \nu_1 + \nu_2 &= 2\xi = \mathrm{tr}(J_{\etab}) > 0 \label{eq:L4f}\\
  &\stepnote{substitute $\nu_1 = \xi + i\zeta$ and $\nu_2 = \xi - i\zeta$ into \eqref{eq:L4c}} & & \notag\\[4pt]
  & & \nu_1\nu_2 &= \xi^2 + \zeta^2 = \det(J_{\etab}) > 0 \label{eq:L4g}\\
  &\stepnote{multiply $(\xi + i\zeta)(\xi - i\zeta)$ in \eqref{eq:L4d}} & & \notag\\[4pt]
  &\steplab{Case II result} & & \mathrm{Re}(\nu_1) = \mathrm{Re}(\nu_2) = \xi > 0 \ \text{and}\ \det(J_{\etab}) > 0 \label{eq:L4h}\\
  &\stepnote{\eqref{eq:L4f} and \eqref{eq:L4g} both hold for every conjugate pair} & & \notag\\[6pt]
  &\steplab{Both cases} & & \mathrm{Re}(\nu_1) > 0 \ \text{and}\ \mathrm{Re}(\nu_2) > 0 \iff \det(J_{\etab}) > 0 \label{eq:L4z}\\
  &\stepnote{\eqref{eq:L4e3} for a real pair; \eqref{eq:L4h} for a conjugate pair} & & \notag\\[6pt]
  &\steplab{Settles} & \text{settles at small steps} &{}\iff \eta_h\eta_r\det(J) > 0 \iff \det(J) > 0 \qquad\square \label{eq:L4y}\\
  &\stepnote{step (e) and \eqref{eq:L4z}; substitute \eqref{eq:L4d}; $\eta_h\eta_r > 0$} & & \notag
\end{alignat}

Because $\rho_h = \bar\rho + a$ and $\rho_r = \bar\rho - a$, the product of the couplings is $\rho_h\rho_r = \bar\rho^2 - a^2$, and \cref{eq:detsplit} follows.
\begin{equation}
  \det(J) = \big(d_h d_r - \bar\rho^2\big) + a^2
  \label{eq:detsplit}
\end{equation}
In this equation, the first term, $d_h d_r - \bar\rho^2$, is positive whenever $S$ is positive definite (\cref{eq:pdcond}), and the curl adds $a^2 \geq 0$. Positive definite $S$ therefore implies the test of \cref{lem:settle}, and the curl can make up a shortfall in the first term, as in the worse misread of \cref{tab:fourteams}, so the curl helps a team with small step sizes settle.

\begin{lemma}[When the team circles]
\label{lem:circle}
Let the partners use step sizes $\eta_h > 0$ and $\eta_r > 0$. The deviation turns around $\bar u$ on every round, which we call \emph{circling} (in suitable coordinates, the deviation follows an elliptical spiral, inward when the eigenvalues of $R$ have size below one and outward when the size is above one; at size exactly one, the deviation stays on an invariant ellipse without decaying, and the path closes only when the angle of rotation is a rational multiple of $2\pi$), exactly when the condition in \cref{eq:circle} holds (proof below).
\begin{equation}
  (\eta_h d_h - \eta_r d_r)^2 + 4\,\eta_h\eta_r\,\rho_h\rho_r < 0 \label{eq:circle}
\end{equation}
\end{lemma}
In this equation, the condition can hold only when $\rho_h\rho_r < 0$, so a team circles only when the two couplings have opposite signs: one partner reads the other's push as helping, and the other reads the reverse. With equal step sizes, the condition becomes $(d_h - d_r)^2 + 4\rho_h\rho_r < 0$, which does not depend on the step size. \emph{Proof of \cref{lem:circle}.} By step (d), the eigenvalues of $R$ are a conjugate pair exactly when the eigenvalues of $J_{\etab}$ are. By step (b), a conjugate pair is exactly the case in which $R$ turns every deviation, and the eigenvalues $\nu_1$ and $\nu_2$ are either two real numbers or a conjugate pair, $\xi \pm i\zeta$ with $\zeta \neq 0$. \Crefrange{eq:L5c}{eq:L5f}, which reuse the sum and product in \cref{eq:L4c,eq:L4d}, derive the condition.
\begin{alignat}{2}
  &\steplab{Difference squared} & (\nu_1 - \nu_2)^2 &= (\nu_1 + \nu_2)^2 - 4\nu_1\nu_2 = \mathrm{tr}(J_{\etab})^2 - 4\det(J_{\etab}) \label{eq:L5c}\\
  &\stepnote{expand both squares; substitute \eqref{eq:L4c} and \eqref{eq:L4d}} & & \notag\\[4pt]
  &\steplab{Case I: real pair} & (\nu_1 - \nu_2)^2 &\geq 0 \label{eq:L5d}\\
  &\stepnote{a real number squared is not negative} & & \notag\\[4pt]
  &\steplab{Case II: conjugate pair} & (\nu_1 - \nu_2)^2 &= (2i\zeta)^2 = -4\zeta^2 < 0 \label{eq:L5e}\\
  &\stepnote{$\nu_1 - \nu_2 = 2i\zeta$ with $\zeta \neq 0$} & & \notag\\[4pt]
  &\steplab{Circling} & \text{circles} &\iff \mathrm{tr}(J_{\etab})^2 - 4\det(J_{\etab}) < 0 \notag\\
  & & &\iff (\eta_h d_h - \eta_r d_r)^2 + 4\,\eta_h\eta_r\,\rho_h\rho_r < 0 \qquad\square \label{eq:L5f}\\
  &\stepnote{only Case II makes \eqref{eq:L5c} negative; expand with \eqref{eq:L4c} and \eqref{eq:L4d}} & & \notag
\end{alignat}
Substituting $\rho_h\rho_r = \bar\rho^2 - a^2$ into \cref{eq:circle} shows that the team circles exactly when \cref{eq:circlea} holds.
\begin{equation}
  a^2 > \bar\rho^2 + \frac{(\eta_h d_h - \eta_r d_r)^2}{4\,\eta_h\eta_r} \label{eq:circlea}
\end{equation}
In this equation, the size of the curl, $|a|$, must outweigh the average coupling, $|\bar\rho|$, so curl is necessary for circling but not sufficient. With equal step sizes and equal steepness, as in the pushing task, the team circles exactly when $|a| > |\bar\rho|$, that is, when the couplings have opposite signs.

\begin{lemma}[How large a step a circling team can take]
\label{lem:stepmax}
Let the partners use step sizes $\eta_h > 0$ and $\eta_r > 0$, and let the team circle (\cref{lem:circle}). The team settles from every starting point exactly when the step sizes satisfy \cref{eq:etamax} (proof below).
\begin{equation}
  \eta_h\eta_r\,(d_h d_r - \rho_h\rho_r) < \eta_h d_h + \eta_r d_r \label{eq:etamax}
\end{equation}
\end{lemma}
In this equation, the left side is $\det(J_{\etab})$ and the right side is $\mathrm{tr}(J_{\etab})$. With equal step sizes, dividing by $\eta\det(J)$ gives the bound in \cref{eq:etamaxeq}.
\begin{equation}
  \eta < \frac{d_h + d_r}{d_h d_r - \rho_h\rho_r} \label{eq:etamaxeq}
\end{equation}
In this equation, the numerator is the trace of $J$ and the denominator is $\det(J)$, which is positive for a circling team. The curl leaves the trace unchanged and adds $a^2$ to the determinant, so more curl lowers the bound. \emph{Proof of \cref{lem:stepmax}.} A circling team has a conjugate pair of eigenvalues of $R$, and by step (c) the team settles exactly when the size of the pair is below one. \Crefrange{eq:L5g}{eq:L5i} solve this condition.
\begin{alignat}{2}
  &\steplab{Size of the pair} & |\mu_1|^2 = |\mu_2|^2 &{}= \mu_1\mu_2 = \det(R) \label{eq:L5g}\\
  &\stepnote{$\mu_2$ is the conjugate of $\mu_1$; determinant = product of eigenvalues} & & \notag\\[4pt]
  &\steplab{Determinant of $R$} & \det(R) &{}= \det(I - J_{\etab}) = 1 - \mathrm{tr}(J_{\etab}) + \det(J_{\etab}) \label{eq:L5h}\\
  &\stepnote{expand the $2 \times 2$ determinant of $I - J_{\etab}$} & & \notag\\[4pt]
  &\steplab{Settling} & \det(R) < 1 &{}\iff \det(J_{\etab}) < \mathrm{tr}(J_{\etab}) \notag\\
  & & &{}\iff \eta_h\eta_r\,(d_h d_r - \rho_h\rho_r) < \eta_h d_h + \eta_r d_r \qquad\square \label{eq:L5i}\\
  &\stepnote{subtract one in \eqref{eq:L5h}; substitute \eqref{eq:L4c} and \eqref{eq:L4d}} & & \notag
\end{alignat}

The test of \cref{eq:pdcond} asks $1.21 > \bar\rho^2$, and \cref{lem:settle} asks $1.21 > \rho_h\rho_r$.
\begin{table}[t]
  \centering\small
  \caption{Four teams against the conditions of \cref{sec:energy}, with $k = 1$\,N/m, $\lambda = 0.1$\,m/N, and $d = 1.1$\,m/N. The last column gives the equal step sizes, $\eta$, in newtons per meter, at which the team settles from every starting point: below 2 divided by the larger eigenvalue of $J$ for a team that does not circle and has two positive eigenvalues (step (c) of \cref{sec:eigen}), and below $\mathrm{tr}(J)/\det(J)$ for a team that circles (\cref{eq:etamaxeq}). The inequality is strict, because at the bound the team does not settle. ``None'' means that no positive step sizes, equal or unequal, settle: $\det(\etab J) = \eta_h\eta_r\det(J) < 0$, so $\etab J$ has a negative real eigenvalue, $\nu$, and $R$ has the eigenvalue $1 - \nu > 1$.}
  \label{tab:fourteams}
    \begin{tabular}{@{}lcccccc@{}}
    \toprule
    Team & $(w_h, w_r)$ & $\bar\rho$ & $d^2 - \bar\rho^2$ & $\det(J)$ & Circles & Equal step sizes that settle \\
    \midrule
    Correct models & $(1, 1)$ & $1$ & $0.21$ & $0.21$ & no & $\eta < 2/2.1 = 0.952$ \\
    \midrule
    Misread (running example) & $(1, -2)$ & $-0.5$ & $0.96$ & $3.21$ & yes & $\eta < 2.2/3.21 = 0.685$ \\
    \midrule
    Worse misread & $(1, -4)$ & $-1.5$ & $-1.04$ & $5.21$ & yes & $\eta < 2.2/5.21 = 0.422$ \\
    \midrule
    Same misread on both sides & $(-2, -2)$ & $-2$ & $-2.79$ & $-2.79$ & no & none \\
    \bottomrule
  \end{tabular}
\end{table}
In the misread team, the eigenvalues of $J$ are $1.1 \pm 1.41i$, so at the step of \cref{fig:bowls}, $\eta = 0.8$\,N/m, both eigenvalues of $R$ have size $\sqrt{1.29} = 1.14$, and the deviation grows without bound. In the worse misread, $S$ is not positive definite: at the deviation $(1, 1)$\,N, $P = -0.8$\,J, so the energy rises on that round at every step size. Even so, $\det(J) > 0$, so small step sizes let the team settle by \cref{lem:settle}. In the same misread on both sides, the curl is zero and no step size settles, because the shared surface is a saddle.

\so{Positive definite $S$ suffices for small step sizes to let the team settle, but the exact condition is $\det(J) > 0$, to which the curl adds $a^2$. A team circles when its curl outweighs the average coupling by enough to cover any mismatch between $\eta_h d_h$ and $\eta_r d_r$ (\cref{lem:circle}), and more curl tightens the condition on the step sizes for settling (\cref{lem:stepmax}).}

\section{The five theses, formally}
\label{sec:theses}

Each thesis below concerns one ingredient of the team update, \cref{eq:teamupdate}: the step sizes, $\etab$, the pull, $S$, or the curl, $A$.

\subsection{Thesis 1: Coupling}
\begin{thesis}
A team requires $\rho \neq 0$: each partner's slope must depend on the other's push.
\end{thesis}
With $\rho_h = \rho_r = 0$, the update separates into $\Delta u_h = -\eta_h(d_h u_h - \ps)$ and $\Delta u_r = -\eta_r(d_r u_r - \ps)$.
\begin{itemize}
  \item \textbf{$\rho = 0$ because the task is split}. Each outcome depends only on its own push. There is nothing to coordinate, so there is no team and no curl.
  \item \textbf{$\rho = 0$ because the partners ignore each other in a shared task} ($w_h = w_r = 0$). Their learning decouples, but the physics does not. Each partner settles at $u = k\ps/(1 + k\lambda)$ as if alone, so the object settles at $p = 2\ps/(1 + k\lambda)$, which overshoots a positive goal when $k\lambda < 1$ and approaches $2\ps$ when effort is cheap. The partners fail to coordinate a task that still requires coordination.
  \item \textbf{$\rho_h = \rho_r \neq 0$}. With equal couplings, both partners descend the same function, so the team behaves like one learner on one shared loss surface (\cref{sec:pullcurl}), tilted by the coupling. When \cref{eq:pdcond} holds, that surface is bowl-shaped with its lowest point at $\bar u$, and with small enough steps the team settles there jointly.
  \item \textbf{$\rho_h \neq \rho_r$}. The coupling that makes teaming possible also makes curl possible. When the two couplings also have opposite signs, the two steepnesses are equal, and both partners use the same step size, as in the pushing task, the team circles (\cref{lem:circle}), inward or outward depending on the step size (\cref{lem:stepmax}).
\end{itemize}
\so{With both couplings at zero, the updates contain no response to the other partner and have no curl, although the task may still be physically interdependent. With coupling, the update has no curl when the two couplings match, has curl when the couplings differ, and circles when the curl outweighs the average coupling, which in the pushing task with equal step sizes means that the couplings have opposite signs.}

\subsection{Thesis 2: Adaptation}
\label{sec:adaptation}
\begin{thesis}
Human factors set the parameters of the human's line of the team update, and the learning algorithm sets the robot's.
\end{thesis}
The human's line is $\Delta u_h = -\eta_h\,(d_h u_h + \rho_h u_r - \ps) + \text{noise}$. We hypothesize that established human factors constructs move the terms of this line. Fatigue and workload may shrink the human's steps and add noise. Multiple-resource theory predicts interference when explanations and control compete for the same resources \citep{wickens2002}, which may add noise. Interpersonal expectancy effects, through which an experimenter's expectations influence participants \citep{rosenthal1978}, may shift $w_h$ and $\eta_h$. Following \citet{lee2004}, we keep three constructs apart. Trust is an attitude, which \citet{lee2004} define as ``the attitude that an agent will help achieve an individual's goals in a situation characterized by uncertainty and vulnerability.'' Reliance is a behavior, which \citet{lee2004} distinguish from trust: how much the human's actions depend on the robot's, which in the model is the coupling, $\rho_h$. The mental model is the human's understanding of how the robot's push affects the task \citep{rousemorris1986}, which in the model is the weight, $w_h$. In the pushing task, $\rho_h = w_h/k$, so reliance follows from the mental model and the physics. Trust guides reliance without determining reliance \citep{lee2004}, so trust enters the model upstream, through how trust shapes $w_h$; over-trust that leads the human to overweight the robot's push appears as $w_h > 1$. Situation awareness (SA), the perception, comprehension, and projection of the current situation, is distinct from the mental models used to form SA \citep{endsley1995}. We hypothesize that SA affects how accurately the human tracks the robot's push, and so $\rho_h$.

\so{Human factors and learning choices enter the model only through the step sizes, the steepness, the couplings, and the noise, so each link above is a hypothesis about those parameters. The regression of Step~3 in \cref{app:recipe} estimates only the products $\eta_h d_h$ and $\eta_h\rho_h$, so testing a link also needs the calibration of \cref{app:index}, such as a known goal and stiffness, or a known step size, and a design that rules out common causes.}

\subsection{Thesis 3: Misalignment}
\begin{thesis}
Curl arises when the partners' couplings differ, $\rho_h \neq \rho_r$. Different models can create curl on any task; different goals create curl only when the partners' models of the task let their pushes interact.
\end{thesis}
Let the human's model be any function, $\hat p_h(u_h, u_r)$, its goal be $\ps_h$, and its loss be $f_h = \tfrac{k}{2}(\hat p_h - \ps_h)^2 + \tfrac{\lambda}{2}u_h^2$. Differentiating by $u_h$ gives $\partial f_h/\partial u_h = k\,(\hat p_h - \ps_h)\,\partial \hat p_h/\partial u_h + \lambda u_h$. Differentiating again by $u_r$, with the product rule, gives the coupling in \cref{eq:sources}.
\begin{equation}
  \rho_h = \frac{\partial^2 f_h}{\partial u_h\,\partial u_r}
  = k\Big[\underbrace{\frac{\partial \hat p_h}{\partial u_h}\frac{\partial \hat p_h}{\partial u_r}}_{\text{(i) mental model}}
    + \underbrace{(\hat p_h - \ps_h)}_{\text{(ii) goal gap}}\,\underbrace{\frac{\partial^2 \hat p_h}{\partial u_h\,\partial u_r}}_{\text{(iii) modeled interaction}}\Big]
  \label{eq:sources}
\end{equation}
In this equation, term (i) is the mental model: for the pushing team, $\hat p_h = (u_h + w_h u_r)/k$ gives $\rho_h = w_h/k$, as in \cref{eq:J}. Term (ii) is what we call the goal gap: where the object is predicted to go relative to where this partner wants the object. Term (iii) is the modeled interaction: whether, in this partner's model, one partner's push changes the effect of the other's. Term (iii) describes the task when the model describes the task correctly. Pushing against a spring makes term (iii) zero, because each newton moves the object the same amount whatever the other partner does. A task in which one push changes the effect of the other makes term (iii) nonzero. For example, if the predicted position is $\hat p_h = (u_h + u_r)/k + \chi\,u_h u_r$, with an interaction coefficient, $\chi$, in meters per square newton, then term (iii) equals $\chi$. Sliding a heavy box past static friction is a nonsmooth version of such an interaction, which \cref{eq:sources} does not cover directly.
\so{Each partner's own effort cost is also a difference between the two objectives, but the effort cost depends only on that partner's push, so the cost adds to the steepness, $d$, and not to the coupling. Different models, term (i), can create curl on any task; models that differ only by a constant offset do not when term (iii) is zero, as in the pushing task. Different goals, term (ii), create curl only through the modeled interaction, term (iii); when both partners use a common correct additive model, a goal gap only moves where the team settles.}

\subsection{Thesis 4: Model repair and settling}
\label{sec:thesis4}
\begin{thesis}
Model repair, settling, and continued responsiveness are distinct. Under the conditions of \cref{prop:curlaware}, a correction that the robot alone applies lets a circling team settle at larger step sizes without repairing either model or freezing the human.
\end{thesis}

\begin{definition}[Full model repair]
\emph{Full model repair} sets both weights to their correct values, $w_h = w_r = 1$, while both partners keep their own goals and positive step sizes.
\end{definition}
Repair specifies the models, not whether the team settles. Repair fixes where the team would settle: with correct models, \cref{eq:eq3,eq:eq4} give $\bar u_h = \bar u_r = k\ps/(2 + k\lambda)$, so the object settles at $p_{\text{repair}} = 2\ps/(2 + k\lambda)$, 0.952\,m in the running example, short of the goal because effort is penalized. Repair does not fix how large a step the team can take: a repaired team settles only for equal step sizes below $2/2.1 = 0.952$\,N/m (\cref{tab:fourteams}), and above that bound the deviation overshoots and grows.

The converse also holds: a team can settle at larger step sizes without repair if the robot keeps its wrong model but takes the disagreement into account when the robot steps. \Cref{eq:Tg,eq:Jg} describe this correction, not a repair. The correction draws on a limited theory of mind, the ability to impute mental states to others \citep{premack1978}, which robotics has long sought to build \citep{scassellati2002}. The robot needs the curl size, $a = (w_h - w_r)/(2k)$, which measures how the human's model differs from its own, but not which model is correct. The curl-aware teammate is a one-sided version of symplectic gradient adjustment \citep{balduzzi2018,letcher2019}, which applies the correction to every player. Here only the robot applies the correction: before stepping, the robot adds $\gamma\,a\,g_h$ to its slope, its own component of $\gamma A^\top \gvec$, scaled by a correction strength, $\gamma$, in newtons per meter. The corrected slopes and their Jacobian are shown in \cref{eq:Tg,eq:Jg}.
\begin{align}
  \gvec^\gamma &= T_\gamma\,\gvec, \qquad T_\gamma = \begin{bmatrix} 1 & 0 \\ \gamma a & 1 \end{bmatrix} \label{eq:Tg}\\
  J_\gamma &= T_\gamma J = \begin{bmatrix} d_h & \rho_h \\ \rho_r + \gamma a d_h & d_r + \gamma a \rho_h \end{bmatrix} \label{eq:Jg}
\end{align}
In these equations, $T_\gamma$ has no units. Because $T_\gamma$ is lower triangular with ones on its diagonal, $\det(T_\gamma) = 1$, so $T_\gamma$ is invertible for every $\gamma$, and the corrected slopes are zero exactly where the original slopes are zero, so the correction leaves the equilibrium, $\bar u$, unchanged. The correction acts on the whole slope field, $\gvec^\gamma = J_\gamma\uvec - \big(\ps,\ (1 + \gamma a)\,\ps\big)$; changing $J$ alone would move the equilibrium.
\Citet{balduzzi2018} and \citet{letcher2019} apply the adjustment to every player at once and analyze that joint correction; to our knowledge, prior work does not give the effect of a one-sided adjustment on the condition on the step sizes for settling, which \cref{prop:curlaware} states.
\begin{corollary}[Curl-aware teammate; corollary of \cref{lem:stepmax}]
\label{prop:curlaware}
Let the partners use step sizes $\eta_h > 0$ and $\eta_r > 0$, with $d_h > 0$ and $d_r > 0$, and let the robot add $\gamma\,a\,g_h$ to its slope, with a correction strength, $\gamma > 0$, in newtons per meter. The correction leaves the equilibrium and $\det(J)$ unchanged and changes the trace of $J$ by $\gamma\,a\,\rho_h$ and the trace of $\etab J$ by $\eta_r\gamma\,a\,\rho_h$. If the uncorrected team circles, then $a\rho_h > 0$ and the trace rises. If, in addition, the corrected team still circles, so that both $\etab J$ and $\etab J_\gamma$ have a conjugate pair of eigenvalues, the condition for settling relaxes from $\eta_h\eta_r\det(J) < \eta_h d_h + \eta_r d_r$ to $\eta_h\eta_r\det(J) < \eta_h d_h + \eta_r\,(d_r + \gamma a\rho_h)$. With equal step sizes, the strict upper bound on the step size rises from $(d_h + d_r)/\det(J)$ to $(d_h + d_r + \gamma a \rho_h)/\det(J)$ (proof in \cref{app:frozen}).
\end{corollary}

Where $\etab J_\gamma$ has real eigenvalues, \cref{prop:curlaware} does not apply, and the test is whether every eigenvalue of $I - \etab J_\gamma$ has size below one. The three conditions of \cref{app:index}, with $J_\gamma$ in place of $J$, give that test. With equal step sizes, $\etab J_\gamma$ has real eigenvalues exactly when $J_\gamma$ does.
In the running example, with $\gamma = 0.6$\,N/m and $a = 1.5$\,m/N, \cref{eq:Jg} gives $J_\gamma$ with rows $(1.1, 1)$ and $(-1.01, 2.0)$\,m/N. The bound rises from 0.685 to 0.966\,N/m, and at $\eta = 0.8$\,N/m the size of the eigenvalues of $R$ falls from 1.14 to 0.76, while both partners' updates still depend on the other. The correction keeps both weights but changes the robot's effective coupling from $\rho_r$ to $\rho_r + \gamma a d_h$, here from $-2$ to $-1.01$\,m/N. The correction does not remove the curl, the circling, or the misread equilibrium, $\bar u = (0.031, 0.966)$\,N; the angle by which $R$ turns in suitable coordinates even grows, from 1.47 to 1.89 radians. A real robot must estimate $a$ and the human's slope, $g_h$; whether the person's own updates stay the same is question Q2 of \cref{sec:open}.

Many other changes can also make a team settle, and \cref{tab:changes} lists six that the model and the literature suggest. The list is not exhaustive, and the changes do not all let the team settle at the step sizes it used before. Slowing down is enough on its own: in the running example, both partners stepping at $\eta = 0.6$\,N/m settle without repair or freezing (\cref{tab:fourteams}).
\begin{table}[t]
  \centering\footnotesize
  \caption{Illustrative changes to a co-adapting team. The changes are not an exhaustive classification, and they do not all let the team settle at unchanged step sizes. The last column pairs each change with a published behavior that resembles the change; none of the studies estimated the terms of the team update, so each pairing is our interpretation, not an identified mechanism.}
  \label{tab:changes}
  \begin{tabularx}{\linewidth}{@{}>{\raggedright\arraybackslash}p{2.3cm}>{\raggedright\arraybackslash}p{3.0cm}>{\raggedright\arraybackslash}p{3.6cm}X@{}}
    \toprule
    Change & What changes in the model & What the change does not establish & Related finding \\
    \midrule
    Hold one partner's push fixed (e.g., the human's) & That partner stops updating and responding (e.g., $\eta_h = 0$). & The other partner settles only under its own step-size condition; the final position can match repair (Thesis~5). & Some participants kept their own strategy while a robot adapted to them \citep{nikolaidis2017ijrr}. \\
    \midrule
    Remove one partner's response to the other (e.g., the robot's) & One coupling becomes zero (e.g., $\rho_r = 0$). & The curl need not become zero, and the team has lost reciprocal responsiveness. & People avoided an algorithm after seeing the algorithm err \citep{dietvorst2015}. Self-play agents overfit to their training partners \citep{strouse2021}, and learned teaming agents decoupled from the human \citep{paleja2024}. \\
    \midrule
    Adopt the partner's goal or model (e.g., the human adopts the robot's) & That partner's loss, and generally its whole row of $J$, changes (e.g., the human's row). & A shared loss does not guarantee settling at the previous step sizes. & Explanations raised acceptance of AI recommendations regardless of correctness \citep{bansal2021}. Language models matched a user's stated beliefs over the truthful answer \citep{sharma2024}. \\
    \midrule
    Reduce both step sizes, keeping them positive & Adaptation slows (e.g., $\eta_h$ and $\eta_r$ halve), and both partners still respond. & Neither model becomes correct; settling still needs \cref{lem:settle,lem:stepmax}. & People recalibrated reaching more slowly when their feedback was less certain \citep{burge2008}. \\
    \midrule
    Repair the models & Both weights equal one, $w_h = w_r = 1$. & Step-size limits remain, and the effort cost keeps the object short of the goal. Repairing one model alone can create curl (\cref{sec:pullcurl}). & A robot identified the person's control law within a differential-game model, yielding stable physical interaction \citep{li2019}. Cross-training improved mental-model convergence and team performance \citep{nikolaidis2013}. An AI update that raised AI accuracy could lower team performance \citep{bansal2019}. \\
    \midrule
    Robot-only correction & The robot's update rule changes (e.g., \cref{eq:Tg}); both weights stay fixed. & The equilibrium is not repaired; \cref{prop:curlaware} gives a conditional relaxation of the step-size condition. & Not yet tested with people; proposed as question Q2 of \cref{sec:open}. \\
    \bottomrule
  \end{tabularx}
\end{table}

\so{Repair fixes where a team settles but not how large a step the team can take, a team with wrong models can settle, and a correction that only the robot applies can let a circling team settle at larger step sizes without repairing either model.}

\subsection{Thesis 5: Evaluation}
\label{sec:thesis5}
\begin{thesis}
The final object position does not, in general, identify whether both partners remained responsive during adaptation.
\end{thesis}
Suppose that the human stops updating at a fixed push, $u_h = c$, so that $\eta_h = 0$ from then on, while the robot keeps its original update, shown in \cref{eq:frozenupd}.
\begin{equation}
  u_r' = u_r - \eta_r\,(\rho_r c + d_r u_r - \ps)
  \label{eq:frozenupd}
\end{equation}
In this equation, the robot's slope, $\rho_r c + d_r u_r - \ps$, is \cref{eq:gr} with the human's push fixed at $c$. \Cref{prop:frozen} states where the object then settles.
\begin{proposition}[Final object position does not identify reciprocal adaptation]
\label{prop:frozen}
Let $d_r > 0$ and $0 < \eta_r < 2/d_r$. The robot settles at $u_r = (\ps - \rho_r c)/d_r$, and the object settles at $p = \big[\,c\,(1 - \rho_r/d_r) + \ps/d_r\,\big]/k$. If $\rho_r \neq d_r$, that position is a straight-line function of $c$ that is not constant, so a fixed human push can produce any final position, including the position reached by a team whose models are both correct (proof in \cref{app:frozen}).
\end{proposition}
In the running example at $\eta = 0.8$\,N/m, the correct-model team settles with pushes of 0.476\,N each, and a human fixed at 0.015\,N, with the misread robot settling at 0.937\,N, puts the object at the same 0.952\,m.

Both teams settle at $\eta = 0.8$\,N/m, whereas the original misread team spirals out at that step (\cref{tab:fourteams}). The two teams' final pushes differ, so the separate pushes tell these two teams apart; in general, telling whether both partners stayed responsive can need the team's response to a perturbation. The construction assumes unconstrained pushes and excludes $\rho_r = d_r$. That a suitable fixed push exists does not show how often people choose one, and a delegated fixed push is not automatically capitulation; the counterexample establishes a loss of reciprocal adaptation, not a motive.

A study of decision support for coordinating patient care \citep{gombolay2018} shows the same point with people. Clinicians accepted high-quality recommendations at a 90\% rate, a rate that fits both calibrated reliance and acceptance of whatever the system proposes. Changing the quality of the recommendations separates the two.

\so{Two teams can put the object at the same final position, one with both partners adapting and one with the human's push fixed. Evaluate the response to the partner alongside the final task outcome.}

\section{Measuring teams as they co-adapt}
\label{sec:measure}

The theory suggests three practices for evaluating human--agent teams. First, report how each partner responded to the other, with its uncertainty, next to the task score, because the final object position does not show whether both partners kept adapting (\cref{prop:frozen}). Second, evaluate both partners as learners and report the disagreement between their models. Holding one partner fixed (e.g., the robot) can help identify the other's response, but the curl depends on both couplings, and averaging over the two models removes the quantity that predicts circling (\cref{eq:curl}). Robot learning can repair $w_r$. Legible motion can communicate the robot's intended goal \citep{dragan2013}. Whether explanations or legible motion also repair the human's estimate of the robot's action effect, $w_h$, needs a direct probe. Third, measure the partners' mental models directly \citep{mathieu2000,cooke2000}. In the model, $w_h$ is the human's predicted effect of a known robot push on the object, not a prediction of the robot's next action, so a direct probe asks the human where the object will end up under specified pushes of both partners.

\subsection{The teaming index}
\label{sec:index}
The final object position does not show whether both partners kept adapting (Thesis~5), so we propose a model-dependent index of how the partners responded to each other. The index needs a log of each partner's actions, a \emph{shared outcome}, $y_t$, that both partners' actions move, and the calibration inputs of \cref{app:recipe}: a baseline, a correct reference slope, and enough variation. The recipe of \cref{app:recipe} turns each action into its contribution to $y_t$ and averages each partner's contributions over windows; $X_{i,n}$ is partner $i$'s average contribution in window $n$, and $\Delta X_{i,n}$ is the change to the next window. Each window must hold exactly one adaptation step of each partner (\cref{app:recipe}). The recipe then regresses each partner's change on the partner's own level and on the other partner's level, as shown for the human in \cref{eq:regress}; the robot's regression swaps the roles.
\begin{equation}
  \Delta X_{h,n} = \beta_{0,h} + \beta_{1,h}\,X_{h,n} + \beta_{2,h}\,X_{r,n} + \varepsilon_n
  \label{eq:regress}
\end{equation}
In this equation, $\beta_{0,h}$ is the intercept, in the units of the contributions, $\beta_{1,h}$ is the human's response to the human's own level, $\beta_{2,h}$ is the response to the robot's level, both without units, and $\varepsilon_n$ is noise; ordinary least squares gives the estimates. To see what the coefficients estimate, write the human's line of the team update in contributions, $x = u/k$, and match its terms to \cref{eq:regress}, as shown in \crefrange{eq:match1}{eq:match3}.
\begin{alignat}{2}
  &\steplab{Team update} & \Delta X_{h,n} &= \eta_h\ps/k - \eta_h d_h\,X_{h,n} - \eta_h\rho_h\,X_{r,n} \label{eq:match1}\\
  &\stepnote{substitute \eqref{eq:gh} into \eqref{eq:steph}; divide by $k$} & & \notag\\[4pt]
  &\steplab{Match coefficients} & \beta_{1,h} &= -\eta_h d_h, \qquad \beta_{2,h} = -\eta_h\rho_h \label{eq:match2}\\
  &\stepnote{compare \eqref{eq:match1} with \eqref{eq:regress}} & & \notag\\[4pt]
  &\steplab{Divide} & -\beta_{2,h}/\beta_{1,h} &= -\rho_h/d_h \label{eq:match3}\\
  &\stepnote{the step size, $\eta_h$, cancels} & & \notag
\end{alignat}
In these equations, the step size cancels, so the ratio of the two coefficients is the slope of the human's best response, $u_h = (\ps - \rho_h u_r)/d_h$: the change in the human's settled level per unit change in the robot's level. \Cref{eq:bslope,eq:omega} estimate that slope for each partner, $i \in \{h, r\}$, and compare the estimated slope with the slope of a correct model, $b_i^*$.
\begin{alignat}{2}
  &\steplab{Best-response slope} & \hat b_i &= -\hat\beta_{2,i}/\hat\beta_{1,i} \label{eq:bslope}\\
  &\stepnote{equals $-\rho_i/d_i$; $\eta_i$ cancels} & & \notag\\[4pt]
  &\steplab{Fraction of correct} & \omega_i &= \hat b_i / b_i^* \label{eq:omega}\\
  &\stepnote{$b_i^*$: slope with a correct model} & & \notag
\end{alignat}
In these equations, $\omega_i$, the fraction of correct, has no units and equals one when partner $i$'s model is correct; in the pushing task, $b_i^* = -1/(1 + k\lambda) = -0.909$. The solo coefficient, $\hat\beta_{1,i}^{\,\text{solo}}$, comes from the same regression in a block in which partner $i$ adapts while the other holds still. \Crefrange{eq:idxC}{eq:idx} define four parts, each between zero and one, a gate, and the index.
\par\vspace{-0.5\baselineskip}
\noindent\begin{minipage}{0.48\linewidth}
\begin{align}
  C &= \min_i\, \min\!\big(1,\ |\hat b_i|\big) \label{eq:idxC}\\
  L &= \min_i\, \min\!\big(1,\ |\hat\beta_{1,i}|\,/\,|\hat\beta_{1,i}^{\,\text{solo}}|\big) \label{eq:idxA}\\
  M &= 1 - \frac{|\omega_h - \omega_r|}{|\omega_h| + |\omega_r|} \label{eq:idxM}
\end{align}
\end{minipage}\hfill
\begin{minipage}{0.48\linewidth}
\begin{align}
  Q &= \min_i \left(1 - \frac{|\omega_i - 1|}{|\omega_i| + 1}\right) \label{eq:idxQ}\\
  G &= \mathbb{I}\big[\hat\beta_{1,h} < 0,\ \hat\beta_{1,r} < 0,\ \hat b_h \hat b_r < 1\big] \label{eq:idxG}\\
  I &= G\,\big(C\,L\,M\,Q\big)^{1/4} \label{eq:idx}
\end{align}
\end{minipage}
\par\vspace{0.25\baselineskip}\noindent

In these equations, the coupling part, $C$, checks that each partner responds to the other (Thesis~1), and the adaptation part, written $L$ for continued learning to keep it apart from the curl, $A$, checks that both partners still adapt as much as alone (Thesis~2). The ratio in \cref{eq:idxA} compares $\eta_i d_i$ during teaming with $\eta_i d_i$ alone, so a change in steepness also moves $L$. The agreement part, $M$, compares the two slopes, each divided by its own correct reference slope (Thesis~3); in the base pushing model, $\omega_i = w_i$, so, when $M$ is defined, $M = 1$ exactly when $w_h = w_r$, but with other references $M = 1$ does not imply zero curl. The accuracy part, $Q$, checks that both divided slopes equal one (Thesis~4). The indicator, $\mathbb{I}[\cdot]$, is one when every condition inside holds and zero otherwise, so the gate, $G$, tests the small-step condition of \cref{lem:settle} under the declared model, not whether the logged team settles at its actual step sizes. The geometric mean makes any zero part a zero index, so a high score on one part cannot hide a zero on another.

\so{The index summarizes how the partners responded to each other under a declared model; the index is not a general detector of capitulation and has not been validated with people. With noisy logs, the index is a descriptive summary unless a measurement model justifies structural recovery (\cref{app:recipe}). A responsive team can score zero: the curl-aware team of \cref{prop:curlaware} settles at $\eta = 0.8$\,N/m, and its index is zero (\cref{tab:index}).}

\section{Open problems and call for experiments}
\label{sec:open}
\label{sec:predictions}
The Jacobian decomposition and the mixed-derivative calculation extend to twice continuously differentiable losses. Our exact global convergence and coefficient-identification results concern the fixed affine update of the two-scalar-action model; for nonlinear gradient updates, the Jacobian gives a local stability analysis near an equilibrium, not a global guarantee without further assumptions. Whether the model describes how people and agents actually adapt is an empirical question. We call on the community to test four predictions, in any task in which both partners' actions move a shared outcome.
\begin{enumerate}[label=Q\arabic*., itemsep=0pt, topsep=2pt]
  \item \textbf{Curl predicts circling.} Does curl estimated from interaction logs predict circling, or a failure to settle, at the step sizes that the partners actually use? Answering the question needs varied logs, coefficients that stay fixed over the period analyzed, and a measurement model for noisy actions (\cref{app:recipe,app:index}).
  \item \textbf{Accounting for the curl.} Does an agent that applies the correction of \cref{prop:curlaware} let teams settle at larger step sizes without the human slowing down or disengaging? Measuring the human's own step size and coupling separates the two explanations.
  \item \textbf{One-sided repair.} Does repairing only one partner's model create curl that repairing both partners' models together does not (\cref{sec:pullcurl})? Agents that learn a model of the human \citep{schrum2022}, with or without teaching the human \citep{schrum2023}, motivate the two conditions; a test must also measure both partners' initial models and how those models change.
  \item \textbf{Goals and interaction.} Is the curl that differing goals create mediated by the modeled interaction (Thesis~3), and, with correct shared models, does it appear only in tasks whose actions interact?
\end{enumerate}
\Cref{app:future} lists further open questions.

\section{Limitations}
\label{sec:limits}

The model is linear and quadratic, has two players, and uses simultaneous gradient steps. The claim that some settled teams capitulated is a hypothesis that the findings in \cref{tab:changes} illustrate but do not establish. The teaming index is exact only for the noiseless base model (\cref{sec:index}), and its behavioral validity is untested. The experiments in \cref{sec:predictions} are designed to test these claims.

\section{Conclusion}
\label{sec:conclusion}

We modeled a human--AI team as two learners and split the team's joint update into a pull toward equilibrium and a curl, which measures misalignment between the partners rather than how accurate either partner is. In the model, settling need not imply correct or matching mental models, and the same final object position can arise with or without reciprocal adaptation. A correction that the robot alone applies can let a circling team settle without repairing either model. These distinctions motivate evaluating adaptation alongside task performance, for example with the teaming index of \cref{sec:index}.

\section*{Statement on the use of AI tools}
Claude (Anthropic) assisted with drafting, revision, derivation checking, and figure scripts; Gemini (Google) and ChatGPT (OpenAI) reviewed drafts.

\bibliographystyle{tmlr}
\bibliography{refs}

\clearpage
\appendix
\counterwithin{equation}{section}
\raggedbottom

\section{Derivations for the model}
\label{app:model}
This appendix gives the step-by-step derivations behind \cref{sec:model}. In the step notes of all appendices, a number in parentheses refers to that equation.

\paragraph{The human's slope.} \Crefrange{eq:chk1}{eq:chk3} check that the first row of \cref{eq:gvec} is the human's slope, \cref{eq:gh}.
\begin{alignat}{2}
  &\steplab{First row of \eqref{eq:gvec}} & g_h &= d_h u_h + \rho_h u_r - \ps \label{eq:chk1}\\
  &\stepnote{row of $J\uvec$, minus $\ps$} & & \notag\\[4pt]
  &\steplab{Substitute} & g_h &= \Big(\tfrac1k + \lambda\Big) u_h + \tfrac{w_h}{k}\,u_r - \ps \label{eq:chk2}\\
  &\stepnote{$d_h$, $\rho_h$ from \eqref{eq:J}} & & \notag\\[4pt]
  &\steplab{Regroup} & g_h &= \frac{u_h + w_h u_r}{k} - \ps + \lambda u_h = (\hat p_h - \ps) + \lambda u_h \label{eq:chk3}\\
  &\stepnote{collect the $1/k$ terms; use \eqref{eq:modelh}} & & \notag
\end{alignat}
In these equations, the last line is \cref{eq:gh}. The second row of \cref{eq:gvec} gives \cref{eq:gr} in the same way, with $h$ and $r$ swapped.

\paragraph{The equilibrium by substitution.} \Crefrange{eq:eq1}{eq:aequil} derive \crefrange{eq:eq4}{eq:equil} of the main text by substitution, one step at a time.
\begin{alignat}{2}
  &\steplab{Human's slope zero} & d_h \bar u_h + \rho_h \bar u_r &= \ps \label{eq:eq1}\\
  &\stepnote{set $g_h = 0$ in \eqref{eq:chk1}} & & \notag\\[4pt]
  &\steplab{Solve for $\bar u_h$} & \bar u_h &= (\ps - \rho_h \bar u_r)/d_h \label{eq:eq1b}\\
  &\stepnote{subtract $\rho_h \bar u_r$; divide by $d_h$} & & \notag\\[4pt]
  &\steplab{Robot's slope zero} & \rho_r \bar u_h + d_r \bar u_r &= \ps \label{eq:eq2}\\
  &\stepnote{set $g_r = 0$ in the second row} & & \notag\\[4pt]
  &\steplab{Substitute} & \rho_r\,(\ps - \rho_h \bar u_r)/d_h + d_r \bar u_r &= \ps \label{eq:eqsub}\\
  &\stepnote{\eqref{eq:eq1b} into \eqref{eq:eq2}} & & \notag\\[4pt]
  &\steplab{Multiply by $d_h$} & \rho_r \ps - \rho_h \rho_r \bar u_r + d_h d_r \bar u_r &= d_h \ps \label{eq:eqmul}\\
  &\stepnote{clear the fraction} & & \notag\\[4pt]
  &\steplab{Solve for $\bar u_r$} & \bar u_r &= \frac{\ps\,(d_h - \rho_r)}{d_h d_r - \rho_h \rho_r} \label{eq:aeq4}\\
  &\stepnote{collect $\bar u_r$ in \eqref{eq:eqmul}; needs $d_h d_r \neq \rho_h \rho_r$} & & \notag\\[4pt]
  &\steplab{Back-substitute} & \bar u_h &= \frac{\ps\,(d_r - \rho_h)}{d_h d_r - \rho_h \rho_r} \label{eq:aeq3}\\
  &\stepnote{\eqref{eq:aeq4} into \eqref{eq:eq1b}; simplify} & & \notag\\[4pt]
  &\steplab{Both rows together} & J\,\bar u &= \ps\,\vec 1 \label{eq:aequil}\\
  &\stepnote{\eqref{eq:eq1} and \eqref{eq:eq2} as one matrix equation} & & \notag
\end{alignat}
In these equations, \cref{eq:aeq4,eq:aeq3,eq:aequil} are \cref{eq:eq4,eq:eq3,eq:equil} of the main text.

\paragraph{The deviation form.} \Crefrange{eq:gap1}{eq:aggap} rewrite the slopes in terms of the deviation, $\uvec - \bar u$, in newtons.
\begin{alignat}{2}
  &\steplab{The slopes} & \gvec &= J\uvec - \ps\,\vec 1 \label{eq:gap1}\\
  &\stepnote{\eqref{eq:gvec}} & & \notag\\[4pt]
  &\steplab{Replace $\ps\vec 1$} & \gvec &= J\uvec - J\bar u \label{eq:gap2}\\
  &\stepnote{\eqref{eq:equil} says $\ps\vec 1 = J\bar u$} & & \notag\\[4pt]
  &\steplab{Factor out $J$} & \gvec &= J\,(\uvec - \bar u) \label{eq:aggap}\\
  &\stepnote{same matrix on both pushes} & & \notag
\end{alignat}
In these equations, \cref{eq:aggap} is \cref{eq:ggap} of the main text. The human's row expands to $d_h u_h + \rho_h u_r - (d_h \bar u_h + \rho_h \bar u_r)$, and the bracket equals $\ps$ by \cref{eq:eq1}.

\section{The energy and positive definiteness}
\label{app:energy}
This appendix holds the energy derivation, the curl on its own, and the three lemmas on positive definiteness that \cref{sec:energy} summarizes. \Crefrange{eq:e1}{eq:grows} derive the energy after one round, one step at a time.
\begin{alignat}{2}
  &\steplab{One round} & u_h' - \bar u_h &= (u_h - \bar u_h) - \eta_h\,g_h \label{eq:e1}\\
  & & u_r' - \bar u_r &= (u_r - \bar u_r) - \eta_r\,g_r \label{eq:e2}\\
  &\stepnote{each partner steps down its slope} & & \notag\\[4pt]
  &\steplab{Energy} & E &= \frac{(u_h - \bar u_h)^2}{\eta_h} + \frac{(u_r - \bar u_r)^2}{\eta_r} \label{eq:e5}\\
  &\stepnote{each squared deviation over its step size} & & \notag\\[4pt]
  &\steplab{Square and add} & E' &= \frac{\big[(u_h - \bar u_h) - \eta_h g_h\big]^2}{\eta_h} + \frac{\big[(u_r - \bar u_r) - \eta_r g_r\big]^2}{\eta_r} \label{eq:e6a}\\
  &\stepnote{substitute \eqref{eq:e1}--\eqref{eq:e2} into \eqref{eq:e5}} & & \notag\\[4pt]
  &\steplab{Expand} & E' &= E - 2\big[(u_h - \bar u_h)\,g_h + (u_r - \bar u_r)\,g_r\big] + \eta_h g_h^2 + \eta_r g_r^2 \label{eq:e6}\\
  &\stepnote{multiply out each square in \eqref{eq:e6a}} & & \notag\\[4pt]
  &\steplab{Name the pull term} & P &= (u_h - \bar u_h)\,g_h + (u_r - \bar u_r)\,g_r \label{eq:pdef}\\
  &\stepnote{the bracket in \eqref{eq:e6}} & & \notag\\[4pt]
  &\steplab{Substitute the slopes} & P &= d_h (u_h - \bar u_h)^2 + d_r (u_r - \bar u_r)^2 + (\rho_h + \rho_r)(u_h - \bar u_h)(u_r - \bar u_r) \label{eq:ae7}\\
  &\stepnote{rows of \eqref{eq:ggap} for $g_h$ and $g_r$} & & \notag\\[4pt]
  &\steplab{After one round} & E' &= E - \underbrace{2P}_{\text{\textcolor{tealc}{pull}}} + \underbrace{\eta_h g_h^2 + \eta_r g_r^2}_{\text{\textcolor{orangec}{overshoot}}} \label{eq:aenergy}\\
  &\stepnote{substitute \eqref{eq:pdef} into \eqref{eq:e6}} & & \notag\\[4pt]
  &\steplab{Energy grows when} & E' > E &\iff \underbrace{\eta_h g_h^2 + \eta_r g_r^2}_{\text{\textcolor{orangec}{overshoot}}} > \underbrace{2P}_{\text{\textcolor{tealc}{pull}}} \label{eq:grows}\\
  &\stepnote{rearrange \eqref{eq:aenergy}} & & \notag
\end{alignat}
In these equations, the energy, $E$, is in joules, because each squared push, in newtons squared, is divided by a step size, in newtons per meter. The \emph{pull term}, $P$, is each partner's deviation times that partner's slope, added over the two partners; \cref{eq:ae7} substitutes the rows of \cref{eq:ggap} for the slopes. Dividing by the step size cancels the step size in each cross term, so $P$ contains no step sizes. In \cref{eq:aenergy}, the \textcolor{tealc}{pull} removes energy wherever $P$ is positive, and the \textcolor{orangec}{overshoot}, which is never negative, adds energy.

\Cref{eq:energy} says that the curl never adds to the pull and enters the energy only through the overshoot. To see how much, we look at the curl on its own before asking when the pull can win. Remove the pull by setting both steepnesses to zero, $d_h = d_r = 0$, and the two couplings to equal and opposite values, $\rho_h = a$ and $\rho_r = -a$. Then $J = A$, the antisymmetric matrix in \cref{eq:A}, and \citet{balduzzi2018} call such games Hamiltonian. The pull term is zero, because $P$ in \cref{eq:e7} depends only on $d_h$, $d_r$, and the sum $\rho_h + \rho_r = a - a = 0$. By \cref{eq:ggap}, the slopes are $g_h = a\,(u_r - \bar u_r)$ and $g_r = -a\,(u_h - \bar u_h)$. Substituting $P = 0$ and these slopes into \cref{eq:energy} gives \cref{eq:spiral}.
\begin{equation}
  E' = E + a^2\big[\eta_h\,(u_r - \bar u_r)^2 + \eta_r\,(u_h - \bar u_h)^2\big]
  \label{eq:spiral}
\end{equation}
In this equation, the bracket is positive whenever the partners are away from $\bar u$, so nothing draws the partners toward $\bar u$, and the energy grows. In continuous time, the overshoot, which grows with the step sizes, vanishes and $E$ stays constant. With equal step sizes, $E = \|\vec g\|^2/(\eta a^2)$, so a constant $E$ is the conservation of $\|\vec g\|^2/2$ that \citet{balduzzi2018} identify for Hamiltonian games.
\so{Every simultaneous step adds energy, at every step size, so the partners circle outward. In a full team, only the pull can remove the energy that the curl adds.}

For one deviation, the pull term, $P$, is a single number, in joules. By \cref{eq:pdef}, $P = (u_h - \bar u_h)\,g_h + (u_r - \bar u_r)\,g_r$: for each partner, the deviation times the slope, added over the two partners. A partner whose deviation and slope are both positive, or both negative, steps toward its equilibrium push, because each partner steps down its slope. For example, a partner pushing harder than its equilibrium push, with a positive slope, eases off. When $P > 0$, the pull term in \cref{eq:energy} lowers the energy, even if one partner steps away from its equilibrium push.

Every term of $P$ multiplies two deviations, and so does the overshoot, because each slope is a weighted sum of the deviations. Doubling both deviations therefore multiplies both the pull term and the overshoot by four, and which one wins does not change. What changes the balance is the mix of the two deviations, which we call the direction.
\begin{workedexample}{Worked example: the pull term in the misread team.}
In the misread team (bottom row of \cref{fig:bowls}), take a deviation of $(1, 1)$\,N from the misread equilibrium, $\bar u = (0.031, 0.966)$\,N. This deviation gives the slopes $g_h = 1.1 + 1 = 2.1$\,m and $g_r = -2 + 1.1 = -0.9$\,m by \cref{eq:ggap}. The robot's slope is negative, so the robot raises its push, away from $\bar u$. Even so, $P = 2.1 - 0.9 = 1.2$\,J, which is positive, so the pull removes energy. Whether the energy falls also depends on the overshoot. At $\eta = 0.8$\,N/m, $E = 2.5$\,J and the overshoot is $0.8\,(2.1^2 + 0.9^2) = 4.18$\,J, so $E' = 2.5 - 2.4 + 4.18 = 4.28$\,J, and the energy rises. The deviation $(2, 2)$\,N gives $P = 4.8$\,J, four times the value at $(1, 1)$\,N. The deviation $(1, -1)$\,N, the same size as $(1, 1)$\,N in a different direction, gives $P = 1.1 + 1 + 1.1 = 3.2$\,J.
\end{workedexample}

The pull removes energy from every starting point only if $P > 0$ for every deviation other than zero. We therefore want $P$ to be positive for every such deviation, and the property of $S$ that guarantees this is called positive definiteness. A square matrix, $B$, is \emph{symmetric} when $B^\top = B$, so that its entries mirror across the diagonal. A symmetric matrix is \emph{positive definite} when $\vec x^\top B\,\vec x > 0$ for every vector $\vec x$ other than zero. The number $\vec x^\top B\,\vec x$, a row times the matrix times a column, is called the \emph{quadratic form} of $B$. The lemmas below use the average coupling, $\bar\rho$, defined in \cref{sec:pullcurl}. \Cref{lem:sym,lem:quad,lem:test} connect $P$ to this definition.

\begin{lemma}[The pull matrix is symmetric]
\label{lem:sym}
The pull matrix satisfies $S^\top = S$, and both of its off-diagonal entries equal $\bar\rho$ (proof in \cref{app:lemmas}).
\end{lemma}

\begin{lemma}[The pull term is the quadratic form of $S$]
\label{lem:quad}
For every deviation, $P = (\uvec - \bar u)^\top S\,(\uvec - \bar u)$. The curl contributes nothing to $P$ (proof in \cref{app:lemmas}).
\end{lemma}

\begin{lemma}[A test for positive definiteness]
\label{lem:test}
The pull matrix is positive definite, that is, $P > 0$ for every deviation other than zero, exactly when the condition in \cref{eq:pdcond} of \cref{sec:energy} holds (proof in \cref{app:lemmas}).
\end{lemma}

In the condition of \cref{eq:pdcond}, the product of the partners' responses to their own pushes, $d_h d_r$, must outweigh the square of the average response to the other's push, $\bar\rho^2$; only with equal steepness does each partner's own response, $d$, have to outweigh $|\bar\rho|$. The condition depends on the sum of the couplings, through $\bar\rho$, and not on their difference, so the curl never enters the test. In the borderline case, $d_h d_r = \bar\rho^2$, $P$ is zero along one direction. Without curl, $\det(J) = 0$ as well, and a deviation along that direction neither grows nor shrinks, so the team does not settle. With curl, $\det(J) = a^2 > 0$, and small step sizes still let the team settle. A matrix with $P \geq 0$ for every deviation is called \emph{positive semidefinite}; the borderline case is semidefinite but not definite, which is why the condition in \cref{eq:pdcond} is strict. \Cref{app:lemmas} shows that \cref{lem:test} is the textbook test that all pivots, all leading principal minors, or both eigenvalues of $S$ are positive.

\section{Proofs of the lemmas}
\label{app:lemmas}
\paragraph{Proof of \cref{lem:sym}.}
Transposing $S$ gives \cref{eq:sym}.
\begin{equation}
  S^\top = \tfrac12\,(J + J^\top)^\top = \tfrac12\,\big(J^\top + (J^\top)^\top\big) = \tfrac12\,(J^\top + J) = S = \begin{bmatrix} d_h & \bar\rho \\ \bar\rho & d_r \end{bmatrix}
  \label{eq:sym}
\end{equation}
In this equation, the first equality transposes \cref{eq:S}, the second transposes the sum term by term, the third uses $(J^\top)^\top = J$, the fourth reorders the sum, and the last averages the off-diagonal entries of $J$ in \cref{eq:J}. The matrix on the right shows the symmetry directly: the entry above the diagonal and the entry below are the same number, $\bar\rho$.

\paragraph{Proof of \cref{lem:quad}.}
Starting from the definition of $P$ and substituting gives \cref{eq:q1}, and the last term of \cref{eq:q1} vanishes by \cref{eq:q4}.
\begin{equation}
  P = (\uvec - \bar u)^\top\gvec = (\uvec - \bar u)^\top J\,(\uvec - \bar u) = (\uvec - \bar u)^\top S\,(\uvec - \bar u) + (\uvec - \bar u)^\top A\,(\uvec - \bar u)
  \label{eq:q1}
\end{equation}
\begin{equation}
  (\uvec - \bar u)^\top A\,(\uvec - \bar u) = a(u_h - \bar u_h)(u_r - \bar u_r) - a(u_r - \bar u_r)(u_h - \bar u_h) = 0
  \label{eq:q4}
\end{equation}
In these equations, the first equality of \cref{eq:q1} writes \cref{eq:pdef}, deviation times slope summed over the partners, as a row times a column; the second substitutes the deviation form of the slopes, \cref{eq:ggap}; and the third substitutes $J = S + A$. \Cref{eq:q4} multiplies out the curl term with $A$ from \cref{eq:A}: the curl's two products cancel. Therefore, $P = (\uvec - \bar u)^\top S\,(\uvec - \bar u)$, and multiplying out with the entries in \cref{eq:sym} gives back \cref{eq:e7}, because $\rho_h + \rho_r = 2\bar\rho$. \Cref{eq:q4} is the reason that the disagreement between the partners' models never helps the pull.

\paragraph{Proof of \cref{lem:test}.}
If $d_h \leq 0$, the deviation $(1, 0)$\,N gives $P = d_h\,(1\,\text{N})^2 \leq 0$ by \cref{eq:e7}, so $S$ is not positive definite. Suppose then that $d_h > 0$. \Cref{eq:pd2,eq:pdneg} complete the square and test the one deviation that can make $P$ small.
\begin{alignat}{2}
  &\steplab{Complete the square} & P &= d_h \Big[(u_h - \bar u_h) + \frac{\bar\rho}{d_h}(u_r - \bar u_r)\Big]^2 + \frac{d_h d_r - \bar\rho^2}{d_h}(u_r - \bar u_r)^2 \label{eq:pd2}\\
  &\stepnote{expand to recover \eqref{eq:e7}} & & \notag\\[4pt]
  &\steplab{Zero the first square} & P &= \frac{d_h d_r - \bar\rho^2}{d_h}\,(1\,\text{N})^2 \ \text{ at the deviation } (-\bar\rho/d_h,\ 1)\,\text{N} \label{eq:pdneg}\\
  &\stepnote{substitute into \eqref{eq:pd2}} & & \notag
\end{alignat}
In these equations, both weights in \cref{eq:pd2} are positive when $d_h d_r - \bar\rho^2 > 0$. Then $P$ is a sum of two nonnegative squares, and $P = 0$ only if $u_r = \bar u_r$, which makes the first square zero only if $u_h = \bar u_h$. Therefore, $P > 0$ for every deviation other than zero. If instead $d_h d_r - \bar\rho^2 \leq 0$, \cref{eq:pdneg} gives a deviation other than zero with $P \leq 0$, so $S$ is not positive definite.

\paragraph{Connection to the textbook tests.} The two weights of the square in \cref{eq:pd2}, $d_h$ and $(d_h d_r - \bar\rho^2)/d_h$, are the \emph{pivots} that Gaussian elimination produces from $S$, and $d_h$ and $d_h d_r - \bar\rho^2$ are the determinants of the top-left entry and of the whole of $S$, its \emph{leading principal minors}. \Cref{lem:test} is therefore the textbook test that all pivots, or all leading principal minors, are positive. The test needs no separate condition $d_r > 0$, because $d_h > 0$ and $d_h d_r > \bar\rho^2 \geq 0$ already force $d_r > 0$. Equivalently, both eigenvalues of $S$ are positive; for the misread team, the eigenvalues are 0.6 and 1.6, along the directions $(1, 1)$ and $(1, -1)$, and $P$ at those two deviations is 0.6 and 1.6 times the squared size, 2\,N$^2$.

\section{Textbook facts quoted verbatim}
\label{app:facts}
\Cref{sec:energy} uses five facts about eigenvalues. Each is quoted below exactly as printed in openly available course materials, so that a reader can check the wording. In the quotations, $\lambda$ denotes an eigenvalue and $A$ a generic matrix; elsewhere in this paper, $\lambda$ is the effort weight and $A$ is the curl.
\begin{enumerate}[label=(\arabic*), leftmargin=*]
  \item \emph{What an eigenvector is} (step (a)): ``an eigenvector of $A$ is a nonzero vector $v$ such that $Av$ and $v$ lie on the same line through the origin. In this case, $Av$ is a scalar multiple of $v$; the eigenvalue is the scaling factor'' \citep[Section~5.1]{margalit2019}.
  \item \emph{Complex eigenvalues come in pairs} (step (b)): ``If $A$ is a matrix with real entries, then its characteristic polynomial has real coefficients, so this note implies that its complex eigenvalues come in conjugate pairs'' and ``both eigenvalues and eigenvectors come in conjugate pairs'' \citep[Section~5.5]{margalit2019}.
  \item \emph{A complex pair rotates and scales} (step (b)): ``the rotation-scaling theorem says that a matrix with a complex eigenvalue behaves similarly to a rotation-scaling matrix,'' and ``a rotation-scaling matrix does exactly what the name says: it rotates and scales (in either order)'' \citep[Section~5.5]{margalit2019}.
  \item \emph{The rule} (step (c)): ``$A^k \to 0$ as $k \to \infty$ if and only if all $|\lambda_i| < 1$'' \citep{mit1806powers}. The notes derive this fact for a matrix with independent eigenvectors and state that ``$A$ is guaranteed to have $n$ independent eigenvectors (and be diagonalizable) if all its eigenvalues are different.'' The rule also holds for a $2 \times 2$ matrix, $R$, with one repeated eigenvalue, $\mu$, and only one direction that $R$ does not turn. By the Cayley--Hamilton theorem, $N = R - \mu I$ satisfies $N^2 = 0$, so $R^n = (\mu I + N)^n = \mu^n I + n\mu^{n-1}N$, which goes to zero exactly when $|\mu| < 1$.
  \item \emph{Trace, determinant, and complex eigenvalues} (\cref{lem:settle,lem:circle}): ``$\mathrm{tr}A = \lambda_1 + \lambda_2$, $\det A = \lambda_1\lambda_2$'' and ``non-real roots if $\det A > \frac14(\mathrm{tr}A)^2$'' \citep{mitla8}. The roots are the roots of the characteristic polynomial of $A$, which are its eigenvalues.
\end{enumerate}

\section{\texorpdfstring{Proofs of \cref{prop:curlaware} and \cref{prop:frozen}}{Proofs of Corollary 1 and Proposition 1}}
\label{app:frozen}
\emph{Proof of \cref{prop:curlaware}.} \Crefrange{eq:C1}{eq:C8} show that the equilibrium and the determinant stay fixed, that the trace rises, and that the settling condition of \cref{lem:stepmax} relaxes.
\begin{alignat}{2}  &\steplab{Equilibrium} & \gvec^\gamma = T_\gamma\gvec = \vec 0 &\iff \gvec = \vec 0 \label{eq:C1}\\
  &\stepnote{multiply by $T_\gamma^{-1}$, which exists because $\det(T_\gamma) = 1$} & & \notag\\[4pt]
  &\steplab{Determinant} & \det(J_\gamma) &= \det(T_\gamma)\,\det(J) = \det(J) \label{eq:C2}\\
  &\stepnote{determinant of a product = product of determinants} & & \notag\\[4pt]
  &\steplab{Trace} & \mathrm{tr}(J_\gamma) &= d_h + (d_r + \gamma a\rho_h) = \mathrm{tr}(J) + \gamma a\rho_h \label{eq:C3}\\
  &\stepnote{sum the diagonal of \eqref{eq:Jg}} & & \notag\\[4pt]
  &\steplab{Opposite signs} & \rho_h\rho_r &< 0 \label{eq:C4}\\
  &\stepnote{\cref{eq:circle} holds, and its first term is not negative} & & \notag\\[4pt]
  &\steplab{Sign of the gain} & a\rho_h &= \tfrac12(\rho_h - \rho_r)\,\rho_h = \tfrac12(\rho_h^2 - \rho_h\rho_r) > 0 \label{eq:C5}\\
  &\stepnote{substitute \eqref{eq:a}; both terms are positive by \eqref{eq:C4}} & & \notag\\[4pt]
  &\steplab{Trace rises} & \mathrm{tr}(J_\gamma) &> \mathrm{tr}(J) \label{eq:C6}\\
  &\stepnote{$\gamma > 0$ and \eqref{eq:C5} in \eqref{eq:C3}} & & \notag\\[4pt]
  &\steplab{Settling} & \eta_h\eta_r\det(J) &{}< \eta_h d_h + \eta_r\,(d_r + \gamma a\rho_h) \label{eq:C7}\\
  &\stepnote{\cref{lem:stepmax} for $J_\gamma$, which circles: diagonal of \eqref{eq:Jg}; substitute \eqref{eq:C2}} & & \notag\\[4pt]
  &\steplab{Condition relaxes} & \eta_h d_h + \eta_r\,(d_r + \gamma a\rho_h) &{}> \eta_h d_h + \eta_r d_r \qquad\square \label{eq:C8}\\
  &\stepnote{$\eta_r\gamma a\rho_h > 0$ by \eqref{eq:C5} and $\gamma > 0$; with equal step sizes, divide \eqref{eq:C7} by $\eta\det(J)$} & & \notag
\end{alignat}

\emph{Proof of \cref{prop:frozen}.} \Crefrange{eq:frozen1}{eq:frozenc} find the robot's settled push, show that the robot settles, and find the fixed push that matches repair.
\begin{alignat}{2}  &\steplab{Best response} & u_r^\ast &= (\ps - \rho_r c)/d_r \label{eq:frozen1}\\
  &\stepnote{set the slope in \eqref{eq:frozenupd} to zero} & & \notag\\[4pt]
  &\steplab{Distance shrinks} & u_r' - u_r^\ast &= (1 - \eta_r d_r)\,(u_r - u_r^\ast) \label{eq:frozenconv}\\
  &\stepnote{subtract $u_r^\ast$ from \eqref{eq:frozenupd}; use $\rho_r c + d_r u_r^\ast = \ps$} & & \notag\\[4pt]
  &\steplab{Robot settles} & |1 - \eta_r d_r| < 1 &\iff 0 < \eta_r < 2/d_r \label{eq:frozenstep}\\
  &\stepnote{each round multiplies the distance by $1 - \eta_r d_r$} & & \notag\\[4pt]
  &\steplab{Object settles} & p &= \big[\,c\,(1 - \rho_r/d_r) + \ps/d_r\,\big]/k \label{eq:frozen}\\
  &\stepnote{substitute \eqref{eq:frozen1} into \eqref{eq:physics}} & & \notag\\[4pt]
  &\steplab{Match repair} & c &= \frac{d_r k\,p_{\text{repair}} - \ps}{d_r - \rho_r} \qquad\square \label{eq:frozenc}\\
  &\stepnote{set \eqref{eq:frozen} equal to $p_{\text{repair}} = 2\ps/(2 + k\lambda)$ (\cref{sec:thesis4}); solve for $c$} & & \notag
\end{alignat}

\section{The recipe for the teaming index}
\label{app:recipe}
The final object position does not show whether both partners kept adapting (Thesis~5), so we propose a model-dependent index of how the partners responded to each other; the index is not a general detector of motives or capitulation. The index needs a log of each partner's actions over time, as pairs of state and action, the shared outcome when the contribution of each action is not known, and four calibration inputs: each action's contribution (Step~1), a baseline for adaptation (Step~3), a correct best-response slope (Step~4), and enough variation to estimate the coefficients. Each step below is a formula to substitute numbers into. The script \texttt{teaming\_index.py}, available at \url{https://github.com/CORE-Robotics-Lab/teaming-without-capitulation} together with two example logs, one of continuous pushes and one of categorical actions, carries out every step and prints each intermediate number.

The recipe works with a \emph{shared outcome}, $y_t$: one logged quantity that both partners' actions move and that the team is trying to change. In the pushing task, the shared outcome is the block's position, $p$. In the cooking game Overcooked-AI \citep{carroll2019}, the shared outcome could be the number of ingredients placed in pots so far. In decision support, the shared outcome is the team's final decision on each case. In a continuous task, such as pushing the block, each partner's action is a number that adds to the shared outcome, so Step~1a gives the contributions directly and Step~1b is skipped. In a discrete task, such as Overcooked-AI, each partner chooses among categorical actions, such as moving, interacting with an object, or staying put. Step~1b then first estimates how much each action advances the shared outcome. Steps~2 to~6 are the same in both cases.

\subsection{Step 1a: Turn each action into a contribution}
Let $z_{i,t}$ be the action of partner $i \in \{h, r\}$ at time step $t$, and let $s_t$ be the state of the task. In the model, a partner's push matters through what the push adds to the shared outcome, as in \cref{eq:physics}. \Cref{eq:uquant} therefore defines each partner's contribution, $x_{i,t}$, the amount by which the action moves the shared outcome. In the pushing task, a push, $u_i$, in newtons, contributes $x_i = u_i/k$, in meters, to the position; with $k = 1$\,N/m, the two have the same numbers but different units.
\begin{equation}
  x_{i,t} = \phi_i(s_t, z_{i,t})
  \label{eq:uquant}
\end{equation}
In this equation, the contribution function, $\phi_i$, gives how much partner $i$'s action moves the shared outcome, in the units of that outcome. Both partners must be measured in the same units, because the index compares their slopes. For a continuous action that adds to the outcome, the contribution is proportional to the action, as for the pushes of the pushing task, $x_i = u_i/k$. For accepting or rejecting an AI's recommendation, a one-or-zero acceptance indicator measures reliance, not a contribution to the final decision. With a rule of accepting the recommendation or keeping the original answer, the final decision is $y = h_0 + \alpha\,(r - h_0)$, for the human's original answer, $h_0$, the recommendation, $r$, and the acceptance, $\alpha \in \{0, 1\}$, so the contribution of accepting is $\alpha\,(r - h_0)$, which depends on the case. A decision-support log therefore needs a declared outcome, a baseline, and this case-dependent mapping before the recipe applies. For several categorical actions, each action has its own contribution, which can depend on the state. Adding a constant to a partner's contributions changes only the intercept of Step~3, so one baseline action of each partner, such as waiting, can be given a contribution of zero.

\subsection{Step 1b (discrete actions): Estimate the contributions when the task does not give them}
Step~1b answers one question: how much does each kind of action move the shared outcome? For example, if the shared outcome is the number of ingredients in the pots, placing an ingredient raises the outcome by one, while moving or staying put raises the outcome by zero. The answer comes from a regression of the outcome's one-step change on which action each partner took. The fitted coefficient of an action is the average change in the outcome when the partner takes that action instead of the baseline action, such as staying put. Log the shared outcome, $y_t$, at every time step. \Cref{eq:phifit} regresses the outcome's change on indicators of each partner's actions.
\begin{equation}
  y_{t+1} - y_t = \phi_0 + \sum_{m \neq m_h^0} \phi_h(m)\,\mathbb{I}[z_{h,t} = m] + \sum_{m \neq m_r^0} \phi_r(m)\,\mathbb{I}[z_{r,t} = m] + \varepsilon_t
  \label{eq:phifit}
\end{equation}
In this equation, $m$ runs over a partner's actions, $m_h^0$ and $m_r^0$ are the two baseline actions, the indicator, $\mathbb{I}[\cdot]$, is one when its condition holds and zero otherwise, $\phi_0$ is the intercept, and $\varepsilon_t$ is noise. Each fitted coefficient is the additive contribution of that action, in the units of the outcome. Reading the coefficients as separate effects of each partner's actions assumes that the two partners' simultaneous actions do not interact, that every action occurs in enough states, and that the state columns capture what else moves the outcome. When the outcome rises only if both partners act at once, for example, no additive split reproduces the outcome, and the recipe needs an explicit rule for dividing the interaction. State features enter as extra columns, and products of state features and action indicators give contributions that depend on the state. To keep the contributions from being fitted to the same steps they describe, fit \cref{eq:phifit} on alternate blocks of windows and apply the fit to the other blocks, then swap; this is called cross-fitting. \Cref{app:index} works through a task with three actions, in which counting only one action measures the two partners in different units and roughly halves the index.

\subsection{Step 2: Average over windows and take differences}
Split the log into windows of $W$ time steps each. \Cref{eq:win,eq:diff} give each partner's average quantity in window $n$, $X_{i,n}$, and its change to the next window.
\begin{alignat}{2}
  &\steplab{Window average} & X_{i,n} &= \frac{1}{W}\sum_{t \in \text{window } n} x_{i,t} \label{eq:win}\\
  &\stepnote{for each partner, $i \in \{h, r\}$} & & \notag\\[4pt]
  &\steplab{Change} & \Delta X_{i,n} &= X_{i,n+1} - X_{i,n} \label{eq:diff}\\
  &\stepnote{next window minus this window} & & \notag
\end{alignat}
In these equations, each window counts as one round of adaptation. The window average, $X_{i,n}$, is the partner's average contribution over the window. The coefficients of Step~3 have the meaning of Step~4 only when each window holds exactly one adaptation step of each partner. The condition holds with one sample per step, $W = 1$, or when each partner's intended contribution changes once per window and its actions within the window are random draws around that intention, away from any limit on the realizable contribution, as in the categorical example of \cref{app:index}. If the partners adapt on every time step and the log is averaged over $W$ steps, the change from window to window follows $R^W - I$, whose entries are not a common multiple of the one-step coefficients. For the correct-model team at $\eta = 0.2$\,N/m, the ratio of Step~4 is $-0.909$ for $W = 1$, $-0.690$ for $W = 10$, and $-0.009$ for $W = 200$. Under the once-per-window schedule, longer windows average out the random choice of actions. One adaptation step per sample is necessary for the coefficient identity of Step~4, but the timing is not sufficient for statistical identification. When the logged averages are noisy realizations of the latent intended contributions, $X_n = \tilde X_n + \vec e_n$, the regressors contain measurement error. For a stationary latent process, $\tilde X_{n+1} = R\,\tilde X_n + \vec\psi_n$, with disturbances, $\vec\psi_n$, uncorrelated with the current latent state, and observation errors independent across windows and of the latent process, with latent covariance, $\Sigma_{\text{lat}}$, and covariance, $\Sigma_{\text{obs}}$, of the independent observation errors, $\vec e_n$, ordinary least squares on \cref{eq:regress} estimates $R\,\Sigma_{\text{lat}}(\Sigma_{\text{lat}} + \Sigma_{\text{obs}})^{-1} - I$ rather than $R - I$, and more windows do not remove the difference. Under such noise, the recipe yields a descriptive diagnostic unless a measurement model, such as a state-space model, justifies structural recovery.

\subsection{Step 3: Run one regression for each partner}
Run the regression of \cref{eq:regress}, in \cref{sec:index}, for each partner, with the roles swapped for the agent. Ordinary least squares, such as the \texttt{LINEST} function of a spreadsheet, gives the estimates. A coefficient that cannot be estimated, because the levels do not vary or the two columns move together, is unidentified, not zero. State variables, if logged, enter as extra columns, which reduces, but does not remove, the risk of mistaking a response to the task for a response to the partner. A \emph{solo block}, a short period before teaming in which each partner adapts while the other holds still, gives a baseline estimate, $\hat\beta_{1,i}^{\,\text{solo}}$, from the same regression without the partner's column.

\subsection{Step 4: Compute each partner's best-response slope}
\Crefrange{eq:match1}{eq:omega}, in \cref{sec:index}, show that the ratio of the coefficients estimates the slope of each partner's best response and compare that slope with its correct value, $b_i^*$. The correct slope, $b_i^*$, is the slope that partner $i$ would have with a correct model of the other. In the base pushing model with each partner's own correct reference, $b_i^* = -1/(k d_i)$, so $\omega_i = k\rho_i = w_i$ even when $d_h \neq d_r$; with other references, objectives, or corrected update rules, $\omega_i$ is a slope relative to a declared reference, not a model weight.

Outside physical tasks, the correct slope needs an assumption. In estimation tasks, two independent, unbiased estimates combine with the smallest squared error when each is weighted by the inverse of its error variance. This weight describes one combination of two estimates, not repeated updates of each other's estimates, so using this weight as the correct best-response slope is an assumption. A human who combines the human's own estimate with the AI's estimate should then follow the AI's estimate with the slope in \cref{eq:wstar}. The slope is positive here because following the AI moves the human's estimate in the same direction as the AI's, whereas in the pushing task a partner eases off when the other pushes harder.
\begin{equation}
  b_h^* = \frac{\sigma_h^2}{\sigma_h^2 + \sigma_r^2}
  \label{eq:wstar}
\end{equation}
In this equation, $\sigma_h^2$ and $\sigma_r^2$ are the error variances of the human working alone and the AI working alone, in the squared units of the estimate, which experiments that compare the team with each member alone already measure; $b_r^*$ swaps the two variances. In binary decisions, the correct reliance follows the AI on the items where the AI is more accurate than the human, which a held-out set binned by confidence can estimate. In simulated games such as Overcooked-AI \citep{carroll2019}, partner $i$'s reference slope, $b_i^*$, can be estimated by varying the other partner's contribution across controlled values, computing partner $i$'s best response at each value under the correct task model, with a stated state, horizon, and rule for ties, and measuring the change in partner $i$'s best-response contribution per unit change in the other partner's contribution. Where no correct slope can be defined, we report the index without $Q$, as $G\,(C\,L\,M)^{1/3}$, with $\omega_i = \hat b_i$.

\subsection{Step 5: Substitute into the index}
\Cref{sec:index} gives the four parts, the gate, and the index, \crefrange{eq:idxC}{eq:idx}, and \cref{app:index} gives the conventions for undefined parts. Near equilibrium, the changes shrink because the slopes shrink, not because the step sizes shrink, and the regression separates the two effects. Without a solo block, the first fifth of the session can serve as the baseline, at the cost of missing any stepping back that happened earlier. The gate is \cref{eq:settle} divided by $d_h d_r$, because $\hat b_h \hat b_r$ estimates $\rho_h\rho_r/(d_h d_r)$; the conditions $\hat\beta_{1,i} < 0$ check that $d_i > 0$. The gate needs no assumption about the steepnesses.

\subsection{Step 6: Report the index next to the task score}
Report $I$ and its four parts next to the task score, never instead of the task score.
The recipe has four known limits, which \cref{app:index} states in full. First, the agreement part compares the two best-response slopes, each divided by its own reference slope, so $M = 1$ implies zero curl only when $d_h b_h^* = d_r b_r^*$, as for the correct references of the base pushing model (\cref{app:index}). Second, the regression needs the partners' levels to vary, so near equilibrium the experimenter must add exploration or deliberate perturbations. Third, differencing noisy window averages can make pure noise look like adaptation, which inflates the adaptation part, and measurement error in the averages biases every coefficient. Fourth, for discrete actions, the recipe needs the update schedule of Step~2 to hold and a shared outcome that can be logged. \Cref{app:index} also applies the index to several teams of the running example (\cref{tab:index}).

\section{Using the teaming index}
\label{app:index}
This appendix collects the assumptions, extensions, and worked examples of the recipe in \cref{app:recipe}, which \cref{sec:index} summarizes.

\paragraph{Undefined parts.} If partner $i$ is known, by intervention or by identification under the base model, to have stopped adapting, $\hat\beta_{1,i} = 0$ and so $\hat b_i$, $C$, $M$, and $Q$ are undefined and reported as a dash, while $L = 0$ and $G = 0$, so $I = 0$. Any other part with a zero denominator is reported as undefined, not as zero, and a part that the log cannot identify is reported separately from a part that is zero.

\begin{workedexample}{Worked example: categorical actions.}
In a simulated assembly task, each partner chooses at each step to add a part, which advances the shared progress by 1, to inspect, which advances progress by 0.5, or to wait, which advances progress by 0. Once per window of 200 steps, each partner updates its intended contribution with the repair team's update, using its own intention and the other partner's realized window average. Each partner turns its intention into probabilities of adding, inspecting, and waiting through its own mix of actions: the human mostly inspects, and the robot mostly adds. The probabilities clip each intention to the largest contribution that the partner's mix can realize, 0.625 for the human and 0.909 for the robot, so the realized contribution equals the intention on average only below that limit. Over the 20 sessions, the clip binds in 13\% of the human's team windows and in 0.6\% of the robot's. With windows of $W = 200$ steps, \cref{eq:phifit} recovers the contributions, 1.000 and 0.500, to three decimals. Over 20 simulated sessions, the known and the estimated contributions both give a teaming index of 0.85 (standard deviation 0.05) and best-response slopes of $-0.78$ and $-0.83$, against the nominal linear reference, $-0.909$. Counting only the add actions, as an indicator of one action would, gives slopes of $-0.32$ and $-1.55$ and an index of 0.45 (0.03). The indicator measures the two partners in different units, because each partner reaches the same contribution with a different mix of actions. Within each window, the random choice of actions also adds noise to the averages, which biases the slopes, here toward zero. With exact correct-model coefficients, the index would be $(1/1.1)^{1/4} = 0.976$, because the coupling part is $|b^*| = 0.909$; the simulation does not separate the noise bias from the clipping and other causes of the gap between 0.976 and 0.85. Because the window averages are noisy realizations of the intentions, these numbers are a descriptive diagnostic, not recovered model weights. The script at \url{https://github.com/CORE-Robotics-Lab/teaming-without-capitulation} reproduces these numbers.
\end{workedexample}

\paragraph{Agreement.} Agreement compares the two divided slopes, $\omega_h$ and $\omega_r$, and $M = 1$ implies zero curl when $d_h b_h^* = d_r b_r^*$, as for the correct references of the base pushing model.

\paragraph{Recovering the parameters.} In the base model, with the original goal, contributions in the original coordinates, and no unknown offsets, a known goal and a known stiffness recover the step size, the steepness, the coupling, and the curl from the coefficients of \cref{eq:regress}, as shown in \crefrange{eq:rec1}{eq:rec5}.
\begin{alignat}{2}
  &\steplab{Intercept} & \beta_{0,i} &{}= \eta_i\ps/k \label{eq:rec1}\\
  &\stepnote{compare \eqref{eq:match1} with \eqref{eq:regress}} & & \notag\\[4pt]
  &\steplab{Step size} & \hat\eta_i &{}= k\,\hat\beta_{0,i}/\ps \label{eq:rec2}\\
  &\stepnote{solve \eqref{eq:rec1} for $\eta_i$} & & \notag\\[4pt]
  &\steplab{Steepness} & \hat d_i &{}= -\hat\beta_{1,i}/\hat\eta_i \label{eq:rec3}\\
  &\stepnote{solve the first identity of \eqref{eq:match2} for $d_i$} & & \notag\\[4pt]
  &\steplab{Coupling} & \hat\rho_i &{}= -\hat\beta_{2,i}/\hat\eta_i \label{eq:rec4}\\
  &\stepnote{solve the second identity of \eqref{eq:match2} for $\rho_i$} & & \notag\\[4pt]
  &\steplab{Curl} & \hat a &{}= (\hat\rho_h - \hat\rho_r)/2 \label{eq:rec5}\\
  &\stepnote{substitute \eqref{eq:rec4} into \eqref{eq:a}} & & \notag
\end{alignat}
In these equations, $\hat\eta_i$ is in newtons per meter, $\hat d_i$, $\hat\rho_i$, and $\hat a$ are in meters per newton, and questions Q1 to Q3 of \cref{sec:open} would use $\hat a$. The intercept shortcut of \cref{eq:rec2} fails for other updates: the curl-aware robot's forcing is $(1 + \gamma a)\ps$, and the shortcut fails whenever the forcing is zero. Otherwise, report the estimated one-round matrix, $\hat R$, whose rows are $(1 + \hat\beta_{1,h},\ \hat\beta_{2,h})$ and $(\hat\beta_{2,r},\ 1 + \hat\beta_{1,r})$, without claiming to recover $J$. The antisymmetric part of $\hat R$ is not, in general, the curl, $A$.

\paragraph{Stability conditions.} With known step sizes, write $\tau = \mathrm{tr}(J_{\etab}) = \eta_h d_h + \eta_r d_r$ and $\kappa = \det(J_{\etab}) = \eta_h\eta_r\det(J)$, both without units, as in \cref{eq:L4c,eq:L4d}. Every eigenvalue of $R$ has size below one exactly when $\kappa > 0$, $\tau - \kappa > 0$, and $4 - 2\tau + \kappa > 0$. \Crefrange{eq:jury1}{eq:jury6} show why, using the eigenvalues of $R$, $\mu_1 = 1 - \nu_1$ and $\mu_2 = 1 - \nu_2$, from step (d) of \cref{sec:eigen}.
\begin{alignat}{2}
  &\steplab{First condition} & \kappa &{}= \nu_1\nu_2 = (1 - \mu_1)(1 - \mu_2) \label{eq:jury1}\\
  &\stepnote{\eqref{eq:L4d}; substitute $\nu_j = 1 - \mu_j$} & & \notag\\[4pt]
  &\steplab{Second condition} & \tau - \kappa &{}= (2 - \mu_1 - \mu_2) - (1 - \mu_1)(1 - \mu_2) = 1 - \mu_1\mu_2 \label{eq:jury2}\\
  &\stepnote{\eqref{eq:L4c} and \eqref{eq:jury1}; multiply out and cancel} & & \notag\\[4pt]
  &\steplab{Third condition} & 4 - 2\tau + \kappa &{}= (2 - \nu_1)(2 - \nu_2) = (1 + \mu_1)(1 + \mu_2) \label{eq:jury3}\\
  &\stepnote{multiply out $(2 - \nu_1)(2 - \nu_2)$; substitute $\nu_j = 1 - \mu_j$} & & \notag\\[6pt]
  &\steplab{Real pair, settles} & |\mu_1| < 1,\ |\mu_2| < 1 &{}\implies \text{all three conditions hold} \label{eq:jury4}\\
  &\stepnote{every factor in \eqref{eq:jury1}--\eqref{eq:jury3} is positive, and $\mu_1\mu_2 < 1$} & & \notag\\[4pt]
  &\steplab{Real pair, converse} & \text{all three hold} &{}\implies |\mu_1| < 1,\ |\mu_2| < 1 \label{eq:jury5}\\
  &\stepnote{\eqref{eq:jury1} and \eqref{eq:jury3} leave both $\mu_j$ in $(-1, 1)$, both above one, or both below $-1$;} & & \notag\\
  &\stepnote{the last two give $\mu_1\mu_2 > 1$, which \eqref{eq:jury2} rules out} & & \notag\\[4pt]
  &\steplab{Conjugate pair} & \tau - \kappa &{}= 1 - |\mu_1|^2 > 0 \iff |\mu_1| = |\mu_2| < 1 \qquad\square \label{eq:jury6}\\
  &\stepnote{$\mu_1\mu_2 = |\mu_1|^2$ in \eqref{eq:jury2}; \eqref{eq:jury1} and \eqref{eq:jury3} are $|1 - \mu_1|^2 > 0$ and $|1 + \mu_1|^2 > 0$} & & \notag
\end{alignat}
In these equations, the three conditions are the products $(1 - \mu_1)(1 - \mu_2)$, $1 - \mu_1\mu_2$, and $(1 + \mu_1)(1 + \mu_2)$. For the curl-aware teammate, the same conditions hold with $J_\gamma$ in place of $J$. Finite noisy logs, adaptation that cannot be observed, and averaging over windows do not by themselves identify these conditions.

\paragraph{Switching between matrices.} The conditions concern one fixed matrix. A sequence of per-window matrices, each with every eigenvalue below one in size, can still produce growing deviations. Take two one-round matrices that alternate, $R_1$ with rows $(0.5, 0.8)$ and $(0.01, 0.5)$, and its transpose, $R_2$, as shown in \crefrange{eq:sw1}{eq:sw4}.
\begin{alignat}{2}
  &\steplab{Each matrix} & \mu &{}= 0.5 \pm \sqrt{0.8 \times 0.01} = 0.589 \ \text{or}\ 0.411 \label{eq:sw1}\\
  &\stepnote{eigenvalues of $R_1$; $R_2$, the transpose, has the same eigenvalues} & & \notag\\[4pt]
  &\steplab{Two rounds} & R_2 R_1 &{}= \begin{pmatrix} 0.2501 & 0.405 \\ 0.405 & 0.890 \end{pmatrix} \label{eq:sw2}\\
  &\stepnote{multiply the rows of $R_2$ by the columns of $R_1$} & & \notag\\[4pt]
  &\steplab{Trace and determinant} & \mathrm{tr}(R_2 R_1) &{}= 1.140, \qquad \det(R_2 R_1) = 0.0586 \label{eq:sw3}\\
  &\stepnote{add the diagonal of \eqref{eq:sw2}; $0.2501 \times 0.890 - 0.405^2$} & & \notag\\[4pt]
  &\steplab{Eigenvalues} & \mu &{}= \tfrac{1}{2}\big(1.140 \pm \sqrt{1.140^2 - 4 \times 0.0586}\big) = 1.086 \ \text{or}\ 0.054 \label{eq:sw4}\\
  &\stepnote{roots of $\mu^2 - 1.140\,\mu + 0.0586 = 0$, from \eqref{eq:sw3}} & & \notag
\end{alignat}
In these equations, every two rounds multiply a deviation along the eigenvector of $R_2 R_1$ by 1.086, so the deviation grows, although each matrix alone shrinks every deviation over many rounds. With persistent noise, a stable fixed matrix leaves the pushes varying around the equilibrium rather than settling at one point. A claim about a whole session therefore needs coefficients that stay fixed over the period, or an analysis of the products of the per-window matrices, and a stated outcome: convergence of the mean, bounded variation, or settling within a tolerance.

\paragraph{Noisy logs.} The regression needs variation: near equilibrium the quantities stop moving, so exploration or deliberate perturbations must supply the variation. Differencing noisy averages biases the own-level coefficient: a partner whose actions are independent noise, with no learning, has $\hat\beta_{1,i} \approx -1$. Such a partner has $\hat\beta_{2,i} \approx 0$, so coupling and the index are near zero. Measurement error can also create cross-coefficients. Consider a constructed case with no cross-response in either latent update, $R = 0.98\,I$, and latent contributions with variances of 1\,m$^2$ and correlation $-0.99$ from correlated outside disturbances. The observation errors are independent, with variances of 0.01\,m$^2$, the reference slopes are $b_i^* = -1/1.1$, and the solo blocks have the same latent and observation variances. \Crefrange{eq:me1}{eq:me7} follow the limit of ordinary least squares from \cref{app:recipe}, $R\,\Sigma_{\text{lat}}(\Sigma_{\text{lat}} + \Sigma_{\text{obs}})^{-1} - I$, to the index.
\begin{alignat}{2}
  &\steplab{Inverse} & (\Sigma_{\text{lat}} + \Sigma_{\text{obs}})^{-1} &{}= \frac{1}{0.04}\begin{pmatrix} 1.01 & 0.99 \\ 0.99 & 1.01 \end{pmatrix} \label{eq:me1}\\
  &\stepnote{$\Sigma_{\text{lat}} + \Sigma_{\text{obs}}$ has rows $(1.01, -0.99)$ and $(-0.99, 1.01)$ and determinant 0.04} & & \notag\\[4pt]
  &\steplab{Human's row} & \big[\Sigma_{\text{lat}}(\Sigma_{\text{lat}} + \Sigma_{\text{obs}})^{-1}\big]_{h} &{}= (0.7475,\ -0.2475) \label{eq:me2}\\
  &\stepnote{multiply the first row of $\Sigma_{\text{lat}}$, $(1, -0.99)$, by \eqref{eq:me1}} & & \notag\\[4pt]
  &\steplab{Coefficients} & \hat\beta_{1,h} &{}= 0.98 \times 0.7475 - 1 = -0.26745 \label{eq:me3}\\
  & & \hat\beta_{2,h} &{}= 0.98 \times (-0.2475) = -0.24255 \label{eq:me3b}\\
  &\stepnote{multiply \eqref{eq:me2} by $R = 0.98\,I$; subtract $I$} & & \notag\\[4pt]
  &\steplab{Slope} & \hat b_h &{}= -(-0.24255)/(-0.26745) \approx -0.907 \label{eq:me4}\\
  &\stepnote{\eqref{eq:bslope} with \eqref{eq:me3} and \eqref{eq:me3b}; the robot's slope is the same by symmetry} & & \notag\\[4pt]
  &\steplab{Solo coefficient} & \hat\beta_{1,h}^{\,\text{solo}} &{}= 0.98 \times 1/1.01 - 1 = -0.0297 \label{eq:me5}\\
  &\stepnote{one partner alone: latent variance over observed variance, times 0.98, minus one} & & \notag\\[4pt]
  &\steplab{Parts} & C &{}= 0.907, \qquad L = \min(1,\ 0.26745/0.0297) = 1 \label{eq:me6}\\
  &\stepnote{\eqref{eq:idxC} and \eqref{eq:idxA} with \eqref{eq:me3}, \eqref{eq:me4}, and \eqref{eq:me5}} & & \notag\\[4pt]
  & & M &{}= 1, \qquad Q = 0.999, \qquad G = 1 \label{eq:me6b}\\
  &\stepnote{\eqref{eq:idxM}--\eqref{eq:idxG} with $\omega_h = \omega_r = 0.907/0.909 = 0.998$ and $\hat b_h\hat b_r = 0.822$} & & \notag\\[4pt]
  &\steplab{Index} & I &{}= (0.907 \times 1 \times 1 \times 0.999)^{1/4} = 0.976 \label{eq:me7}\\
  &\stepnote{\eqref{eq:idx} with \eqref{eq:me6} and \eqref{eq:me6b}} & & \notag
\end{alignat}
In these equations, the latent updates have no cross-response, yet the noise produces a cross-coefficient of $-0.243$ (each step keeps full precision and rounds only for display) and an index of 0.976, which matches the index of ideal repair, $(1/1.1)^{1/4} = 0.976$, to three digits. The adaptation part alone can still mistake noise for adaptation. The solo block has the same bias, which the ratio in \cref{eq:idxA} partly cancels.

\paragraph{Categorical actions and the shared outcome.} For categorical actions, the coefficients have the meaning of Step~4 only under the update schedule of Step~2, and an estimated contribution function adds its own error. The recipe also needs a shared outcome that can be logged; without one, neither the contributions nor the index can be computed.

\begin{workedexample}{Worked example: the index on teams of the running example.}
\Cref{tab:index} applies the recipe to the running example, first with the true coefficients and then with coefficients estimated from simulated logs. The simulated logs come from the team update with exploration noise, a step size of $\eta = 0.2$\,N/m, and a solo block for each partner; the script at \url{https://github.com/CORE-Robotics-Lab/teaming-without-capitulation} reproduces the last column. In the human-stops row, the human's step size is zero, but exploration noise still moves the human's push, so the regression estimates the human's coefficients from that drift; the true-model entries follow the convention under ``Undefined parts'' above. The curl-aware team settles at $\eta = 0.8$\,N/m with both partners responsive, yet its index is zero, because the corrected robot's best-response slope has the opposite sign from the correct slope; a zero index is not proof of capitulation. A team that delegates the task can score well on the task and zero on the index. The last two rows show the prediction behind question Q3: repairing one side lowers agreement.
\end{workedexample}

\begin{table}[h!]
  \centering\small
  \caption{The teaming index, \cref{eq:idx}, on the running example ($k = 1$, $\lambda = 0.1$, $b_h^* = b_r^* = -0.909$). Columns $C$ to $I$ use the true coefficients. The last column, $\hat I$, uses coefficients estimated from 4{,}000 simulated rounds with exploration noise. A dash marks a part that is undefined, because a partner has stopped adapting, or that does not change the result once another part is zero.}
  \label{tab:index}
  \begin{tabularx}{\linewidth}{@{}Xcccccc@{}}
    \toprule
    Team & $C$ & $L$ & $M$ & $Q$ & $I$ & $\hat I$ \\
    \midrule
    Repair ($w_h = w_r = 1$) & 0.91 & 1 & 1 & 1 & \textbf{0.98} & 0.97 \\
    \midrule
    Robot misreads, team still circling ($w_r = -2$) & 0.91 & 1 & 0 & 0 & \textbf{0} & 0 \\
    \midrule
    Human stops adapting ($\eta_h = 0$) & -- & 0 & -- & -- & \textbf{0} & 0 \\
    \midrule
    Robot ignores the human ($w_r = 0$) & 0 & 1 & -- & -- & \textbf{0} & 0 \\
    \midrule
    Curl-aware teammate ($\gamma = 0.6$) & 0.51 & 1 & 0 & 0 & \textbf{0} & 0 \\
    \midrule
    Both discount the other by half ($w_h = w_r = 0.5$) & 0.45 & 1 & 1 & 0.67 & \textbf{0.74} & 0.73 \\
    \midrule
    Then only the robot repairs ($w_r = 1$) & 0.45 & 1 & 0.67 & 0.67 & \textbf{0.67} & 0.68 \\
    \bottomrule
  \end{tabularx}
\end{table}

\section{Future work}
\label{app:future}
The four questions of \cref{sec:open} leave seven further questions open.
\begin{enumerate}[label=\arabic*.]
  \item \textbf{Many partners.} With $N$ partners, the antisymmetric part of $J$ has $N(N-1)/2$ entries. Which pairs carry the curl, and can a team repair one pair at a time?
  \item \textbf{Nonlinear tasks.} How large is term (iii) of \cref{eq:sources} in real manipulation, driving, and design tasks?
  \item \textbf{Noise.} When does noise, rather than curl, set how close a team can settle?
  \item \textbf{Step sizes.} How large may each step size be before the overshoot wins, and how does fast robot learning interact with curl?
  \item \textbf{Language-model agents.} Can $\eta_r$ and $\rho_r$ be estimated from dialogue, and does sycophancy appear as $f_r \to f_h$ in those estimates?
  \item \textbf{Shared welfare.} If both partners minimize one shared total cost, the team has no curl. If the partners instead minimize different subjective estimates of the team's cost, differences between those estimates can create curl. How should each partner account for uncertainty about the other's model when constructing a welfare objective?
  \item \textbf{Human models of learning.} Bounded-memory models \citep{nikolaidis2017ijrr} describe people who switch between discrete strategies. Which tasks fit that model better than gradient steps, and does the choice change which adaptation mechanisms the model predicts?
\end{enumerate}

\end{document}